\documentclass{article}

\usepackage{microtype}
\usepackage{graphicx}
\usepackage{booktabs}
\usepackage{amsmath}
\usepackage{amssymb}
\usepackage{bm}
\usepackage{placeins}
\usepackage{tikz}
\usetikzlibrary{arrows.meta, positioning}

\usepackage{hyperref}

\newcommand{\AppDomainBed}{\ref{sec:app_domainbed}}
\newcommand{\AppFrozen}{\ref{sec:supp_dinov3}}
\newcommand{\SecDomainBed}{\ref{sec:domainbed}}
\newcommand{\SecFrozen}{\ref{sec:dinov3}}
\newcommand{\AppTabTrainPACS}{\ref{tab:domainbed2}}
\newcommand{\AppTabOraclePACS}{\ref{tab:domainbed3}}
\newcommand{\AppTabCittaPACS}{\ref{tab:citta1}}
\newcommand{\AppTabCittaOH}{\ref{tab:citta2}}
\newcommand{\AppTabTrainOH}{\ref{tab:domainbed5}}
\newcommand{\AppTabOracleOH}{\ref{tab:domainbed6}}
\newcommand{\AppTabTrainVLCS}{\ref{tab:domainbed_vlcs}}
\newcommand{\AppTabTrainTerra}{\ref{tab:domainbed_terra1}}
\newcommand{\AppTabLastTerra}{\ref{tab:domainbed_terra3}}

\usepackage[accepted]{mlsys2025}
\makeatletter\renewcommand{\mlsys@appearing}{Preprint.}\makeatother
\hypersetup{pdftitle={Geometric Subspace Learning for Domain Generalization},pdfauthor={Aristeidis Bifis, Emmanouil Z. Psarakis},pdfsubject={}}

\usepackage[capitalize]{cleveref}

\mlsystitlerunning{Geometric Subspace Learning for Domain Generalization}

\begin{document}

\twocolumn[
\mlsystitle{Geometric Subspace Learning for Domain Generalization}

\begin{mlsysauthorlist}
\mlsysauthor{Aristeidis Bifis}{upatras}
\mlsysauthor{Emmanouil Z.~Psarakis}{upatras}
\end{mlsysauthorlist}

\mlsysaffiliation{upatras}{Computer Engineering \& Informatics Department, University of Patras, Patras, Greece}

\mlsyscorrespondingauthor{Aristeidis Bifis}{bifis@ceid.upatras.gr}
\mlsyscorrespondingauthor{Emmanouil Z.~Psarakis}{psarakis@ceid.upatras.gr}

\mlsyskeywords{Domain Generalization, Representation Learning, Subspace Projection, DomainBed}

\vskip 0.1in

\begin{abstract}
Models deployed outside their training distribution lose accuracy, and the remedies that recover it at test time multiply serving cost; a recent test-time augmentation method, for example, evaluates the network on 101 views of every input. We present a domain generalization regularizer whose cost is confined to training and that leaves the deployed model unchanged: a learned linear projection is trained to map within-class deviations into its null space while anchoring class centroids in its row space, compactifying the embedding space without collapsing class structure. Because the projection composes linearly with the classification head, the two fold into a single matrix after training, so the served network has exactly the parameters, FLOPs and latency of the baseline, while the training-time terms avoid SVD and add about 1.5\% to a ResNet-50 training step regardless of the number of classes. Paired with the CORAL alignment loss, the regularizer outperforms all fourteen DomainBed baselines, including CORAL, on PACS and Office-Home, and exceeds the reported accuracy of CORAL with test-time augmentation at 1/101 of its inference compute. Applied to frozen DINOv3 embeddings, where the backbone is shared and only a linear probe is trained, it improves over an ERM probe on all four benchmarks under leave-one-domain-out model selection.
\end{abstract}
]

\begin{NoHyper}\printAffiliationsAndNotice{}\end{NoHyper}

\section{Introduction}
\label{sec:intro}
A fundamental challenge in classification is distribution shift: a model trained on data from a specific distribution learns representations biased toward that distribution's statistical characteristics, so performance degrades on data from a different, unseen domain even when the semantic classes are unchanged, e.g., a network trained on natural photographs failing to classify sketches of the same categories. This is not incidental but an inherent consequence of training via empirical risk minimization on fixed, labeled datasets. Learning a model that overcomes this limitation, known as Domain Generalization (DG), remains an open and actively studied problem: the goal is a model whose internal representations are, to the extent possible, free of domain-specific information, so that its predictions are not influenced by domain-specific biases. For deployed systems this is a recurring operational problem rather than a corner case: the data a production model receives drifts away from the data it was trained on, and keeping accuracy up under such drift is a standing cost of operating ML systems \cite{sculley2015hidden,bhardwaj2022ekya}.

During training, we are given labeled data from one or more source domains, and the challenge is to generalize to a target domain that is entirely unseen during training or validation; since the space of possible test domains is unbounded, rigorously evaluating whether a model is genuinely generalizing is itself non-trivial. This setting is formalized in \cref{sec:method}.

The proposed solutions in the literature fall broadly into three categories. The first focuses on domain alignment: encouraging the model to learn representations in which the source domains do not occupy disjoint regions of the feature space. The second explores data augmentation strategies that enrich the training set with transformations reducing domain-specific signals or synthesizing characteristics absent from the original data. The third defers the problem to inference time, adapting the model or augmenting its input for every test sample \cite{sun2020test,wang2021tent,zhang2022memo,lin2026class}.

These families differ sharply in where they pay for robustness. Training-time methods pay once, when the model is trained; test-time methods pay on every prediction. CI-TTA \cite{lin2026class}, for instance, aggregates the predictions of the network on 100 deformed variants of each test image plus the original, multiplying inference compute by 101, and test-time adaptation methods add backward passes to the serving path \cite{sun2020test,wang2021tent,zhang2022memo}. For a model served at scale, a per-prediction overhead is paid on every request for the lifetime of the deployment, so a method whose cost is confined to training, and whose deployed form is indistinguishable from the baseline, is preferable whenever it matches or exceeds their accuracy. This zero inference cost is shared by every training-time regularizer, including the DomainBed baselines, which then differ in accuracy and training time. For a regularizer on per-(domain, class) statistics, a naive implementation synchronizes with the host for every such pair, so its overhead grows with the number of classes, to $+59\%$ of a training step at 65 classes; ours stays near $1.5\%$ regardless (\cref{sec:cost}).

The proposed method builds upon the alignment perspective, treating domain generalization as a problem of constrained representation learning. We seek representations that are not only confined to a compact, structured space but also cluster by class rather than by domain, a distinction that many alignment-based methods fail to enforce explicitly. We propose a solution that simultaneously addresses both objectives: learning a constrained representation space in which intra-class compactness is preserved across domains, while inter-class separation is maintained. The mechanism we use for this, a learned linear projection inserted between the backbone and the classifier, exists only during training: because it composes linearly with the classification head, the two are folded into a single matrix once training ends, in the spirit of structural re-parameterization \cite{guo2020expandnets,ding2021repvgg}. The deployed network is therefore identical in architecture, parameter count, FLOPs and latency to the baseline it regularizes. \Cref{sec:method} analyzes our methodology in full detail.

\noindent Our experimental results validate this approach. After an ablation study of the proposed loss terms, we present results under the DomainBed~\cite{gulrajani2020search} protocol on four standard benchmarks, PACS, VLCS, Office-Home, and TerraIncognita. We further evaluate the same geometric regularization on frozen, pretrained embeddings across all four datasets, a stringent test in which the constraint cannot be absorbed by an adapting backbone and must earn its accuracy through classifier geometry alone. This evaluation isolates its contribution from CORAL, showing that the complementary technique can also be effective independently. Under leave-one-domain-out model selection, it does so on all four benchmarks, under stylistic as well as photometric shift.

\noindent In summary, our contributions are:
{\setlength{\topsep}{0pt}\setlength{\partopsep}{0pt}%
\begin{itemize}\setlength{\itemsep}{2pt}\setlength{\parsep}{0pt}
\item A geometric regularizer for domain generalization, consisting of a range loss and a null loss on a learned projection, computed with an $m\times m$ linear solver instead of an SVD and with running class centroids (\cref{sec:method}).
\item A deployment-neutral design: the projection folds into the classifier after training, so serving costs exactly what the baseline costs, against $101\times$ the inference FLOPs for CORAL with test-time augmentation, and a synchronization-free implementation keeps the training overhead at about $1.5\%$ of a ResNet-50 step for any number of classes (\cref{sec:cost}).
\item An evaluation under the full DomainBed protocol, in which the method outperforms all fourteen baselines on PACS and Office-Home and exceeds the reported accuracy of CORAL with test-time augmentation, and an evaluation on frozen DINOv3 embeddings, where a shared backbone is adapted only through a linear probe (\cref{sec:experiments}).
\end{itemize}}

\section{Related Work}
\label{sec:related}

One of the earliest and most influential formal treatments of domain generalization is Domain-Invariant Component Analysis (DICA) \cite{muandet2013domain}, a kernel method that learns a transformation of the input data minimizing a \textit{distributional variance} across source domains while preserving the input-output predictive relationship, together with a learning-theoretic bound showing that the expected error on unseen domains grows with this variance. Although formulated in a classical kernel-learning setting, DICA establishes the central intuition underlying much of the later representation-based literature, including our own: aligning the statistical properties of learned representations across domains is a principled strategy for improving out-of-distribution robustness.

We evaluate our method on four standard domain generalization benchmarks. PACS~\cite{li2017deeper} spans four domains, Photo, Art Painting, Cartoon, and Sketch, over seven categories, with a large stylistic gap between domains. Office-Home~\cite{venkateswara2017deep} spans four domains, Art, Clipart, Product, and Real World, over 65 finer-grained categories. VLCS~\cite{fang2013unbiased} combines Caltech101, LabelMe, SUN09, and VOC2007 as four domains over five categories, reflecting classical, real-world dataset bias. TerraIncognita~\cite{beery2018recognition} consists of wildlife camera-trap images from four geographic locations, where shift arises from background and camera placement rather than style.

A prominent line of work seeks to directly align the statistical properties of learned representations across domains. A foundational method in this direction is CORAL (Correlation Alignment), introduced by \citet{sun2016return}, which reduces domain shift by minimizing the Frobenius norm between the covariance matrices of source and target feature distributions, avoiding adversarial training or complex distribution-matching objectives. Deep CORAL~\cite{sun2016deep} later incorporated this alignment objective as a differentiable loss term optimized jointly with the classification objective. Although both methods were originally developed for domain adaptation, where target-domain samples are available during training, the DomainBed framework adapts Deep CORAL to domain generalization by aligning the feature means and covariances of all source domains pairwise, without target-domain access. It is this DomainBed formulation of Deep CORAL that our method builds upon, extending the alignment objective with a learned projection mechanism and a complementary projection loss term that explicitly encourage intra-class compactness and inter-class separation in the learned representation space.

A significant challenge in evaluating domain generalization methods fairly is the lack of standardized experimental protocols, as methods are often compared under different datasets, backbones, hyperparameters, and model selection criteria. DomainBed~\cite{gulrajani2020search} addresses this by providing a unified PyTorch framework that standardizes training and evaluation across multi-domain datasets, baseline algorithms, and model selection strategies, including in-domain validation, leave-one-domain-out cross-validation, and oracle test-domain validation, treating model selection as a first-class component of evaluation; notably, a carefully tuned ERM~\cite{vapnik1999overview} baseline with ResNet-50 proves surprisingly competitive under this protocol. We adopt the DomainBed evaluation protocol throughout all experiments.

Under this protocol, ResNet-50 accuracy has kept rising, mostly through changes to how the network is optimized rather than to what it represents: optimizers designed for domain generalization (GENIE~\cite{cho2025one}), gradient alignment across source domains (GGA~\cite{ballas2025gradient}, Arith~\cite{wang2025balanced}), regularization toward the pretrained weights (HR-Mixout~\cite{aminbeidokhti2026high}) and stronger ERM recipes (ERM++~\cite{teterwak2025erm}). Others add substantial machinery: SFT~\cite{li2025seeking} trains a second, landscape-refiner network; IU~\cite{zhao2026unlearning} scores training samples with influence functions, which per epoch takes $30$ to $146$ times as long as ERM; and GUIDE~\cite{thomas2025whats} runs a diffusion model on every test input. We do not position our regularizer as a competitor to these pipelines: it is a single loss on the penultimate features, costing about $1.5\%$ of a training step and nothing at inference, that can be combined with optimizer- and recipe-level changes like the above. We therefore evaluate it where its effect is isolated, against the DomainBed baselines under an identical protocol and in particular against CORAL, the objective it extends, and compare with the accuracies these methods report in \cref{sec:domainbed}.

An orthogonal perspective is taken by \citet{lin2026class}, where Class-Invariant Test-Time Augmentation (CI-TTA) operates entirely at inference time and is complementary to training-based approaches. It generates multiple class-identity-preserving deformed views of each test image, feeds them through a pre-trained model, and aggregates predictions via confidence-guided filtering, demonstrating consistent gains on PACS and Office-Home across different DG algorithms and backbones. We compare our method against CI-TTA in \cref{sec:experiments}, both in accuracy and in inference cost.

Test-time methods more broadly trade serving cost for robustness. Test-time training \cite{sun2020test} and Tent \cite{wang2021tent} update model parameters on the test stream, MEMO \cite{zhang2022memo} adapts on each test point using a set of augmentations of it, and T3A \cite{iwasawa2021test} maintains class prototypes from test data to adjust the classifier online. Ensembles, including ensembles of moving-average models for domain generalization \cite{arpit2022ensemble}, multiply inference compute and memory by the number of members. Closest to our deployment profile are weight-averaging methods such as SWAD \cite{cha2021swad} and model soups \cite{wortsman2022model}, which improve out-of-distribution accuracy while serving a single model of unchanged size. They act on how weights are combined rather than on the training objective, and are therefore orthogonal to the regularizer proposed here.

Our projection layer is a train-time-only construct, a pattern with precedent in efficient inference. RepVGG \cite{ding2021repvgg} trains multi-branch blocks that are algebraically merged into a single convolution for deployment, ExpandNets \cite{guo2020expandnets} train linearly over-parameterized layers that are contracted back into a compact network, and batch normalization is routinely folded into the preceding layer before serving \cite{jacob2018quantization}. In those works the extra linear structure aids optimization; in ours it provides the coordinate system in which the geometric constraints are imposed, and it is folded away in the same manner.

A parallel line of work replaces task-specific backbones with large-scale, self-supervised foundation models, such as DINOv3~\cite{simeoni2025dinov3}, whose frozen representations transfer well without finetuning. Frozen backbones are also attractive from a systems standpoint: a single backbone can be shared across tasks with its embeddings computed once, so adaptation reduces to training a linear head, and linear probing of frozen features can be more robust out-of-distribution than full fine-tuning \cite{kumar2022fine}. This is not without caveats: since such models are pretrained on web-scale, loosely curated corpora, images resembling standard benchmark domains (e.g., sketches, cartoons, clipart) may already have been seen during pretraining, blurring the train/unseen-domain separation the DG setting assumes~\cite{kim2022broad}. Despite this, such backbones are increasingly adopted as DG baselines. We follow this convention in \cref{sec:dinov3}, evaluating our geometric regularization on top of frozen DINOv3 embeddings; since the backbone is fixed, any observed gain isolates the effect of our projection losses from the pretraining data itself.

Treating class-discriminative and domain-specific information separately, with differentiated losses, is established in domain adaptation: DADA~\cite{peng2019domain} disentangles them with a variational disentangler, adversarial domain and class identifiers, mutual-information minimization and a reconstruction decoder, and \citet{toldo2021unsupervised} shape the features of a segmentation network with clustering, orthogonality and sparsity losses around class prototypes, both using unlabeled target data. In domain generalization, mDSDI~\cite{bui2021exploiting} trains two ResNet-50 encoders with adversarial, covariance-based disentanglement and meta-learning objectives, and runs both at test time. We share their premise but not their machinery: no target data, no auxiliary network, and the two subspaces are the range and null space of a single linear map, orthogonal complements by construction, which is folded into the classifier after training. With the same backbone and training-domain validation, our method matches or exceeds the accuracy reported for mDSDI on all four benchmarks ($86.9/79.3/72.9/48.1$ vs.\ $86.2/79.0/69.2/48.1$ on PACS/VLCS/Office-Home/TerraIncognita; Appendix~\AppDomainBed).

The geometric principles underlying our method draw on a line of work originally developed for adversarial robustness. In \citet{bifis2023developing}, orthogonality constraints are enforced between the noise and the range space of a denoising autoencoder's intermediate representations, and between the reconstructed signal and the null space of the pseudoinverse decoder, formulated via Lagrange multipliers to cleanly separate adversarial noise from useful signal. This was extended by \citet{bifis2025orthocnn} to convolutional layers within an adversarial training framework. The core insight of both works, that structured subspace constraints improve the separation of desired from undesired signal components, transfers naturally to domain generalization, where the analogous goal is separating domain-specific variation from class-discriminative structure. This paper's contribution is the adaptation of this principle to domain generalization, the design of two complementary loss terms that enforce class-discriminative structure without SVD, and the centroid tracking strategy that makes this tractable at scale.

\section{Proposed Framework}
\label{sec:method}
\subsection{Preliminaries}
\paragraph{Domain Generalization Setting:}
Let us consider that a domain $\mathcal{D}$ is defined via the joint probability function $f_{\mathcal{X},\mathcal{Y}}(.,.)$ of the mixed pair $\mathcal{X},\mathcal{Y}$ of random variables, with $\mathcal{X}:\Omega\subset \mathbb{R}^{H\times W \times C}$ denoting the input image space, and $\mathcal{Y}\in \{1,2,\cdots,K\}$ the label space of the $K$ semantic classes of the domain. Let us also denote by:

\begin{equation}
    \mathcal{S}=\{\mathcal{D}_i\}_{i=1}^{N_s}
\end{equation}
the collection of $N_s$ domains that share the same above-mentioned $K$ semantic classes, one of which, $\mathcal{D}_t$, is the unseen \emph{target} domain, while the remaining $N_s-1$ are the source domains available for training.

\noindent Then, the estimation of the \emph{a posteriori} conditional pdf \begin{equation}
    f_{\mathcal{Y}|\mathcal{X}_t}(y|\mathbf{x}_t)\label{apost}
\end{equation}
solely from the set of source domains $\mathcal{S}\setminus \mathcal{D}_t$, with ``$\setminus$'' denoting the set difference operator, constitutes the problem of \emph{domain generalization}.

Note that although the marginal pdfs $f_{\mathcal{X}_i}(\mathbf{x}), i \in \{1,2,\cdots,N_{s}\}\setminus t$ may vary significantly across domains, the class semantics encoded in $\mathcal{Y}$ remain consistent, making cross-domain generalization of the input-to-label mapping the central challenge.

\begin{figure}[h]
\centering
\begin{minipage}[b]{\linewidth}
\centering
\begin{tikzpicture}[
    box/.style={draw, rounded corners, minimum width=1.8cm,
                minimum height=1.0cm, align=center, thick, font=\small},
    arrow/.style={-{Stealth[length=3mm]}, thick},
    node distance=0.8cm
]
\node[box, fill=blue!15] (backbone) {ResNet\\Backbone\\$g_1(\cdot;\bm{\phi}_1)$};
\node[box, fill=green!20, right=of backbone] (head) {Classification\\Head\\$g_2(\cdot;\bm{\phi}_2)$};
\node[left=0.5cm of backbone] (input) {$\mathcal{X}$};
\node[right=0.5cm of head] (output) {$\mathcal{H}(\bm{\theta})$};
\draw[arrow] (input) -- (backbone);
\draw[arrow] (backbone) -- node[above, font=\scriptsize]
    {$\mathcal{Z}(\bm{\phi}_1)$} (head);
\draw[arrow] (head) -- (output);
\end{tikzpicture}
\\[0.1em]
\small (a) DomainBed baseline.
\end{minipage}
\\[0.4em]
\begin{minipage}[b]{\linewidth}
\centering
\resizebox{\linewidth}{!}{
\begin{tikzpicture}[
    box/.style={draw, rounded corners, minimum width=1.8cm,
                minimum height=1.0cm, align=center, thick, font=\small},
    arrow/.style={-{Stealth[length=3mm]}, thick},
    node distance=1.5cm
]
\node[box, fill=blue!15] (backbone) {ResNet\\Backbone\\$g_1(\cdot;\bm{\phi}_1)$};
\node[box, fill=orange!25, right=of backbone] (proj) {Projection\\Layer\\$g_0(\cdot;\mathbf{w})$};
\node[box, fill=green!20, right=of proj] (head) {Classification\\Head\\$g_2(\cdot;\bm{\phi}_2)$};
\node[left=0.5cm of backbone] (input) {$\mathcal{X}$};
\node[right=0.5cm of head] (output) {$\mathcal{H}(\bm{w},~\bm{\theta})$};
\draw[arrow] (input) -- (backbone);
\draw[arrow] (backbone) -- node[above, font=\scriptsize]
    {$\mathcal{Z}(\rm{\phi}_1)$} (proj);
\draw[arrow] (proj) -- node[above, font=\scriptsize]
    {$g_0\big(\mathcal{Z}(\rm{\phi}_1);\bm{w}\big)$} (head);
\draw[arrow] (head) -- (output);
\end{tikzpicture}
}
\\[0.3em]
\small (b) Proposed architecture.
\end{minipage}
\caption{(a) The DomainBed baseline comprises a ResNet backbone and a
classification head. (b) The proposed method inserts the projection layer
$g_0(\cdot;\mathbf{w})$, parameterized by %
$\bm{w}$, between the two. The resulting network collapses the projection layer and the classification head into a single matrix.}
\label{Fig_1}
\end{figure}
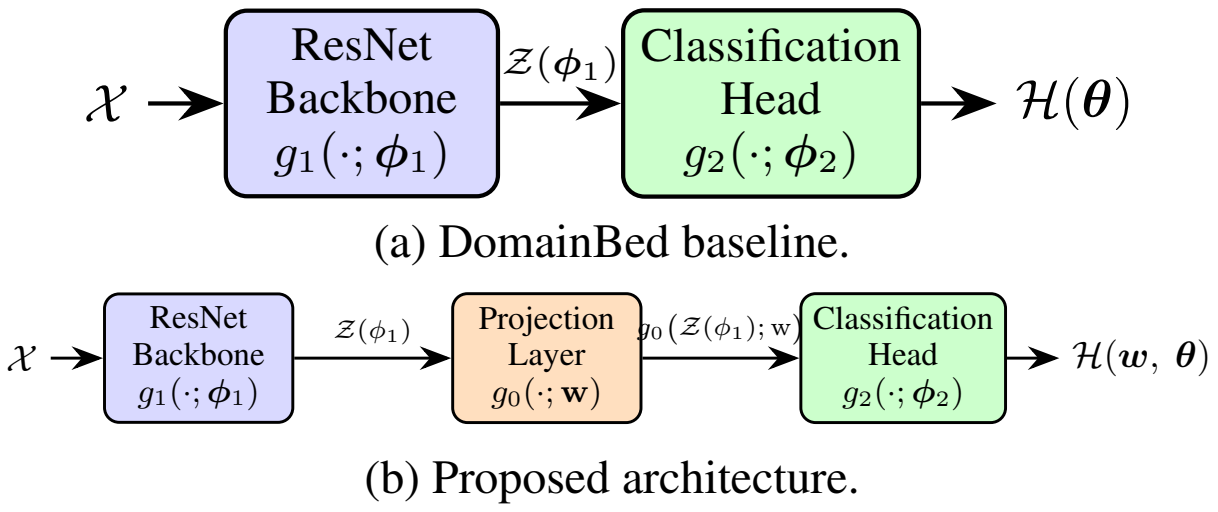

\paragraph{Model Architecture:} Adopting the architecture proposed by \citet{sun2016deep}, the model comprises a backbone feature extractor and a classification head, as illustrated in \cref{Fig_1}(a).
\noindent The backbone is parameterized by $\bm{\phi}_1$ and maps the RV $\mathcal{X}$ to a $d$-dimensional RV $\mathcal{Z}(\bm{\phi}_1)$ which constitutes the feature representation of $\mathcal{X}$ into the latent space:
\begin{equation}
\mathcal{Z}(\bm{\phi}_1)=g_1\big(\mathcal{X};\bm{\phi}_1\big),~\mathcal{Z}(\bm{\phi}_1)\in\mathbb{R}^{d}\label{head}
\end{equation}
where $d$ denotes the feature dimensionality.

\noindent The classification head, on the other hand, is parameterized by $\bm{\phi}_2$ and maps the parameterized RV $\mathcal{Z}(\bm{\phi}_1)$ to a $K$-dimensional RV $\mathcal{H}(\bm{\theta})$, that is:
\begin{eqnarray}
    \mathcal{H}(\bm{\theta})&=&g_2\big(\mathcal{Z}(\bm{\phi}_1);\bm{\phi}_2\big)
    =g_2\Big(g_1\big(\mathcal{X};\bm{\phi}_1\big);\bm{\phi}_2\Big)
\end{eqnarray}
where $\bm{\theta}=\{\bm{\phi}_j\}_{j=1}^2$, and that constitutes the desired predictions.

\paragraph{Classification Objective:} In the simplest form, the model parameters $\bm{\theta}$ are optimized by
minimizing the cross-entropy loss aggregated across all source domains:

\begin{equation}
L_0({\bm{\theta}})=\mathbb{E}_{f_{\mathcal{S}\setminus \mathcal{D}_t}} \bigg[ \mathbb{E}_{f_{\mathcal{X}_i,\mathcal{Y}}}\Big[c\big(\mathcal{X}_i,\mathcal{Y};\bm{\theta}\big)\Big]\bigg] \label{OBF}
\end{equation}
where $c(.,.)$ denotes the cross-entropy loss. However, this objective function alone is insufficient for solving the domain generalization problem, as it does not discourage the model from learning domain-specific features that fail to transfer to unseen distributions.

\paragraph{CORAL loss for Domain Alignment:}
To improve generalization across domains, we employ CORrelation ALignment (CORAL)~\cite{sun2016deep}, in the form implemented in DomainBed, which encourages the learned feature representations to exhibit similar first- and second-order statistics across source domains. To this end, let:
\begin{equation}
    C_{\mathcal{Z}_i}(\bm{\phi}_1)=\mathbb{E}_{f_{\mathcal{X}_i}}\Big[\bar{\mathcal{Z}}_i(\bm{\phi}_1)\bar{\mathcal{Z}}_i(\bm{\phi}_1)^T\Big],
    ~i\in\{1,\ldots,N_s\}\setminus t
\end{equation}
be the covariance matrix of the embeddings of the image space $\mathcal{X}_i$ of the $\mathcal{D}_i$ source domain, where:
\begin{equation}
\bar{\mathcal{Z}}_i(\bm{\phi}_1)=\mathcal{Z}_i(\bm{\phi}_1)-\mathbf{m}_{\mathcal{Z}_i}(\bm{\phi}_1) \nonumber
\end{equation}
and $\mathbf{m}_{\mathcal{Z}_i}(\bm{\phi}_1)=\mathbb{E}_{f_{\mathcal{X}_i}}\big[\mathcal{Z}_i(\bm{\phi}_1)\big]$ is the corresponding mean.

\noindent Then, if $\mathcal{D}_{i_1},~\mathcal{D}_{i_2}$ are two source domains, the pairwise CORAL loss that quantifies the discrepancy between their means and covariance matrices is defined as:
\begin{equation}
\begin{split}
    L^{(i_1,i_2)}_{\rm{CORAL}}(\bm{\phi}_1)={}&\frac{1}{d}\big\|\mathbf{m}_{\mathcal{Z}_{i_1}}(\bm{\phi}_1)-\mathbf{m}_{\mathcal{Z}_{i_2}}(\bm{\phi}_1)\big\|_2^2\\
    &+\frac{1}{d^2}\big\| C_{\mathcal{Z}_{i_1}}(\bm{\phi}_1)-C_{\mathcal{Z}_{i_2}}(\bm{\phi}_1)\big\|_F^2
\end{split}
\end{equation}
where $\|A\|_F$ denotes the Frobenius norm of matrix $A$.
The full CORAL loss is obtained by averaging
over all pairs of source domains, that is:
\begin{equation}
L_{\rm{CORAL}}(\bm{\phi}_1)=\frac{1}{\binom{N_s-1}{2}}\sum_{{i_1<i_2\in \{1,\ldots,N_s\} \setminus t}}L^{(i_1,i_2)}_{\rm{CORAL}}(\bm{\phi}_1).\label{coral}
\end{equation}
Note that while the classification objective promotes semantic discrimination, feature distributions extracted from different domains may still differ due to domain-specific appearance variations. CORAL addresses this by aligning the mean and covariance structure of the latent representations across source domains, reducing distributional discrepancy in the feature space without requiring access to target domain data. The CORAL loss acts as a regularization term complementing the classification objective.
By combining the CORAL loss with the objective function defined in \cref{OBF} we obtain the following total loss:

\begin{equation}
    L({\bm{\theta}})=L_0({\bm{\theta}})+\lambda_{\rm{coral}}L_{\rm{CORAL}}(\bm{\phi}_1)\label{TOBF}
\end{equation}
where $\lambda_{\rm{coral}} > 0$ controls the contribution of the alignment term. By penalizing mean and covariance discrepancies between source domains, CORAL encourages the backbone $g_1(.;\bm{\phi}_1)$ to suppress domain-specific variation in the feature space while preserving class-discriminative structure through the supervised classification loss.

\paragraph{Limitations of CORAL-based Alignment:}
While the combined objective of classification and CORAL alignment yields representations that are both discriminative and statistically consistent across domains, it does not explicitly constrain the geometry of the feature space: there is no guarantee that same-class features occupy a compact region across domains, nor that inter-class separation is preserved under domain shift, since the CORAL loss operates purely on first- and second-order statistics of the whole domain, with no awareness of class structure. This motivates the explicit geometric constraints on the feature space with respect to class identity that we describe next.

\subsection{The Proposed Geometric Projection Framework}
\paragraph{Motivation and Core Idea:}
The limitations identified in the previous section suggest that explicit geometric constraints on the feature representations in the latent space are necessary to complement the CORAL alignment objective. To this end, we draw inspiration from the works of \citet{bifis2023developing,bifis2025orthocnn}, where the enforcing of orthogonality constraints between signal and noise subspaces in the context of adversarial robustness was proposed. The central insight of the proposed framework is that learned representations can be geometrically decomposed into a desired signal component and an undesired residual component, and that explicitly constraining these components to occupy orthogonal subspaces leads to cleaner, more robust representations. We observe that an analogous decomposition arises naturally in the domain generalization setting, and adapt this geometric framework accordingly.

\paragraph{Decomposing the Feature Representations:}
It is clear from \cref{head} that $\mathcal{Z}(\bm{\phi}_1)$ constitutes the transformation of RV $\mathcal{X}$ into the latent space $\mathbb{R}^d$. Let us consider that $\mathcal{Z}_{i|k}(\bm{\phi}_1)$ denote the transformation of the conditional RV $\mathcal{X}_i|\mathcal{Y}=k$. Then, we propose to decompose this transformation into the following two components:
\begin{equation}
\mathcal{Z}_{i|k}(\bm{\phi}_1)=\mathcal{Z}_k(\bm{\phi}_1)+\Delta\mathcal{Z}_{i|k}(\bm{\phi}_1)\label{head_dec}
\end{equation}
where $\mathcal{Z}_k(\bm{\phi}_1) \in \mathbb{R}^{d}$ denotes the \emph{class-discriminative component}, the part of the transformation that captures semantic information relevant to the $k$-th class and is ideally invariant to domain, and $\Delta\mathcal{Z}_{i|k}(\bm{\phi}_1) \in \mathbb{R}^{d}$ denotes the \emph{residual component}, which captures domain-specific variation and other intra-class deviations that are irrelevant to the classification task.

\noindent The proposed decomposition is analogous to the above-mentioned signal-plus-noise model \cite{bifis2023developing,bifis2025orthocnn}, with the domain shift playing the role of adversarial noise. Namely, just as adversarial perturbations corrupt the signal in the input space, domain-specific variation corrupts the semantic structure of the learned embeddings. Thus, our goal now is to use a mechanism that explicitly separates the conditional RV $\mathcal{Z}_{i|k}(\bm{\phi}_1)$ into the two components, suppressing the residual $\Delta\mathcal{Z}_{i|k}(\bm{\phi}_1)$ while preserving the class-discriminative component $\mathcal{Z}_k(\bm{\phi}_1)$.
\paragraph{Projection Architecture:}
In order to achieve the above-mentioned decomposition, we introduce a learned fully connected linear projection layer, that is:
\begin{equation}
g_{0}\big(g_1(\mathcal{X};\bm{\phi}_1);\mathbf{w}\big)=Wg_1(\mathcal{X};\bm{\phi}_1),~W\in \mathbb{R}^{m \times d}\label{ll}
\end{equation}
where $d$ is the backbone feature dimensionality and $m$ is the projection dimensionality, as a lightweight architectural addition between the backbone $g_1(.,\bm{\phi}_1)$ and the properly modified classification head $g_2(\cdot;\bm{\phi}_2)$, which now takes inputs in $\mathbb{R}^{m}$ instead of $\mathbb{R}^{d}$, with $m<d$, as shown in \cref{Fig_1}(b). $W$ denotes the matrix form of the parameter vector $\mathbf{w}\in \mathbb{R}^{md}$.

\noindent We must stress at this point that since $m < d$, the matrix $W$ is fat and therefore admits a non-trivial null space of dimension $d-m$, which is essential for the geometric decomposition we seek to enforce. Note also that all $md$ elements of matrix $W$ are learned and jointly optimized with the rest of the network.

\noindent The linear projection layer $g_{0}(\cdot;\mathbf{w})$ defined in \cref{ll} splits $\mathbb{R}^d$ into two orthogonal subspaces. The row space of $W$, spanned by its $m$ rows, defines the subspace into which class-discriminative information should be projected, while the null space of $W$, the orthogonal complement of the row space in $\mathbb{R}^d$, defines the subspace into which domain-specific residuals should be suppressed. Thus, regarding matrix $W$, the two geometric objectives we want to enforce are therefore\footnote{A natural but impractical approach to enforce these constraints would be to perform a Singular Value Decomposition (SVD) of $W$ at each training step. However, the computation of SVD on every step is computationally expensive and can introduce instability during training. We instead use the efficient differentiable surrogates proposed in Subsection 3.3.}:
\begin{enumerate}
    \item the class-discriminative component $\mathcal{Z}_k(\bm{\phi}_1)$ should have no projection onto the null space of $W$, that is:
    \[\big(I-W^T (W W^T)^{-1} W\big)\mathcal{Z}_k(\bm{\phi}_1)=\mathbf{0},\] where $\mathbf{0}$ is an all zero vector of length $d$, while:
    \item the residual component $\Delta\mathcal{Z}_{i|k}(\bm{\phi}_1)$ should have no projection onto its row space, that is:
    \[W\Delta\mathcal{Z}_{i|k}(\bm{\phi}_1)=\mathbf{0},\] where $\mathbf{0}$ is an all zero vector of length $m$.
\end{enumerate}
The losses of Subsection 3.3 enforce these two objectives, using the class centroids introduced next as estimates of $\mathcal{Z}_k(\bm{\phi}_1)$.

\paragraph{Class Centroids as Signal Proxies:}
The decomposition in \cref{head_dec} requires an explicit estimate of the class-discriminative component $\mathcal{Z}_k(\bm{\phi}_1)$ for each class $k \in \mathcal{Y}$. However, the true domain-invariant representation of a class is not directly observable; it is precisely what the network is being trained to produce. We therefore adopt the following approach: since samples belonging to the same class should ideally map to the same latent representation regardless of their source domain, we treat the \emph{class centroid} in the latent space as a proxy for the ideal class-discriminative component.

\noindent Formally, for the $k$-th class, the centroid for the $\mathcal{D}_i$ source domain and the centroid across all source domains can be defined as follows:
\begin{eqnarray}
\bm{\mu}_{i|k}(\bm{\phi}_1)
&=& \mathbb{E}_{f_{\mathcal{X}_i|\mathcal{Y}=k}}\big[\mathcal{Z}_{i|k}(\bm{\phi}_1)\big]\\
\bm{\mu}_k(\bm{\phi}_1)
&=& \mathbb{E}_{f_{\mathcal{S}\setminus \mathcal{D}_t}}\Big[\mathbb{E}_{f_{\mathcal{X}_i|\mathcal{Y}=k}}\big[\mathcal{Z}_{i|k}(\bm{\phi}_1)\big]\Big]\nonumber\\
&=&\mathbb{E}_{f_{\mathcal{S}\setminus \mathcal{D}_t}}[\bm{\mu}_{i|k}(\bm{\phi}_1)].
\end{eqnarray}
Replacing $\mathcal{Z}_k(\bm{\phi}_1)$ in \cref{head_dec} by its proxy $\bm{\mu}_k(\bm{\phi}_1)$, the residual component is estimated by the deviation of each sample from the centroid of its class, which splits into two parts:
\begin{equation}
\begin{split}
\Delta\mathcal{Z}_{i|k}(\bm{\phi}_1)\approx{}&\mathcal{Z}_{i|k}(\bm{\phi}_1)-\bm{\mu}_k(\bm{\phi}_1)\\
={}&\big(\mathcal{Z}_{i|k}(\bm{\phi}_1)-\bm{\mu}_{i|k}(\bm{\phi}_1)\big)\\
&+\big(\bm{\mu}_{i|k}(\bm{\phi}_1)-\bm{\mu}_k(\bm{\phi}_1)\big).
\end{split}\label{res_split}
\end{equation}
The first part captures intra-class appearance variation within a domain, and the second the domain-specific shift of the class centroid. Ideally both vanish, so that all instances of the $k$-th class collapse to a single point regardless of domain; enforcing geometric constraints on the residual and on $\bm{\mu}_k(\bm{\phi}_1)$ w.r.t.\ $\mathbf{w}$ and $\bm{\phi}_1$ drives the network toward this configuration.

\noindent We emphasize that the class centroids appear only in the training objective and are not used during inference; the learned geometry is baked into $W$ through training.

\subsection{Geometric Projection Losses \& Full Objective Function}

\paragraph{Range Loss:}
The first geometric constraint requires the within-class residuals $\Delta\mathcal{Z}_{i|k}(\bm{\phi}_1)$, which are irrelevant to class identity, to lie in the null space of $W$, so that they do not appear in the output of the projection. We enforce this by penalizing the projection of the estimated residual of \cref{res_split} onto the row space of $W$:
\begin{align}
L&_{\rm{RANGE}}(\mathbf{w},\bm{\phi}_1)\nonumber\\
&=\mathbb{E}_{f_{\mathcal{S}\setminus \mathcal{D}_t}}\!\bigg[ \mathbb{E}_{f_{\mathcal{X}_i|\mathcal{Y}=k}}\!\Big[\big\|W\big(\mathcal{Z}_{i|k}(\bm{\phi}_1)-\bm{\mu}_{k}(\bm{\phi}_1)\big)\big\|_2^2\Big]\bigg]\nonumber\\
&=\mathbb{E}_{f_{\mathcal{S}\setminus \mathcal{D}_t}}\!\bigg[ \mathbb{E}_{f_{\mathcal{X}_i|\mathcal{Y}=k}}\!\Big[\big\|W\big(\mathcal{Z}_{i|k}(\bm{\phi}_1)-\bm{\mu}_{i|k}(\bm{\phi}_1)\big)\big\|_2^2\Big]\nonumber\\
&\qquad+\big\|W\big(\bm{\mu}_{i|k}(\bm{\phi}_1)-\bm{\mu}_{k}(\bm{\phi}_1)\big)\big\|_2^2\bigg],\label{range_loss}
\end{align}
where the cross term vanishes because the deviation from $\bm{\mu}_{i|k}(\bm{\phi}_1)$ has zero mean under $f_{\mathcal{X}_i|\mathcal{Y}=k}$. The range loss thus penalizes both parts of the residual of \cref{res_split} in the row space of $W$. Note that this loss requires no matrix inversion or decomposition. The application of $W$ itself serves as the projection, making it computationally efficient and fully differentiable.

\paragraph{Null Loss:}
The second geometric constraint enforces that class centroids $\bm{\mu}_k(\bm{\phi}_1)$ are preserved in the row space of $W$, equivalently, that their null space component is zero. This ensures that the class-discriminative signal, as represented by the centroids, is not discarded by the projection. Thus, the null loss penalizes the magnitude of this null space component across all class centroids:
\begin{equation}
\begin{split}
&L_{\rm{NULL}}(\mathbf{w},\bm{\phi}_1)=\\
&\quad\frac{1}{K}
\sum_{k=1}^{K}\Big|\Big|
\big(I - W^T(WW^T)^{-1}W\big)\bm{\mu}_k(\bm{\phi}_1)
\Big|\Big|_2^2
\end{split}
\end{equation}
where $||\mathbf{x}||_2$ denotes the $l_2$ norm of vector $\mathbf{x}$. Minimizing $L_{\rm{NULL}}(\mathbf{w},\bm{\phi}_1)$ w.r.t. $\mathbf{w},\bm{\phi}_1$ encourages the learned projection $W$ to align its row space with the directions spanned by the class centroids, ensuring that the projection preserves rather than discards class-discriminative structure.\footnote{Rescaling $W$ by $\alpha<1$ and the head by $1/\alpha$ lowers $L_{\rm{RANGE}}(\mathbf{w},\bm{\phi}_1)$ by $\alpha^2$ without changing predictions, but not for free: in our DomainBed implementation, weight decay on all parameters penalizes the larger head, and $L_{\rm{NULL}}(\mathbf{w},\bm{\phi}_1)$, computed with $(WW^T+\epsilon I)^{-1}$ and $\epsilon=10^{-6}$ in all experiments, grows as the singular values of $W$ shrink, steeply near $\sqrt{\epsilon}$.}

\paragraph{Total Training Objective Function:}
The two above defined geometric losses are combined with the objective function defined in \cref{TOBF} to form the following total training loss:
\begin{align}
L_T(\mathbf{w},\bm{\theta})
={}&L(\bm{\theta})+\lambda_{\rm{range}}
L_{\rm{RANGE}}(\mathbf{w},\bm{\phi}_1)\nonumber\\
&+\lambda_{\rm{null}}
L_{\rm{NULL}}(\mathbf{w},\bm{\phi}_1)
\end{align}
where $ \lambda_{\rm{range}},\, \lambda_{\rm{null}} > 0$ are scalar hyperparameters controlling the relative contribution of each term. The above defined objective function encourages the network to learn representations that are semantically discriminative, statistically aligned across domains, compact within classes, and geometrically structured.

\paragraph{Complementarity with CORAL:}
The proposed geometric losses are complementary, not redundant, to the CORAL alignment objective: CORAL narrows the gap between domain distributions at the statistical level, without awareness of class structure, while our losses anchor the row space of $W$ to the class centroids and suppress within-class residuals in that same subspace. Each term has a distinct role: alignment of the overall feature statistics of the domains comes from CORAL, class compactness in the projected space, both within each domain and across domains, from the range loss, and inter-class separation from the classification loss, with the null loss encouraging the projection to retain the centroid directions along which the classes are separated. The combination thus addresses domain generalization from two mutually reinforcing perspectives: global distributional alignment and local geometric structure.

\paragraph{Deployment by Folding:}
The projection layer, the class centroids and both geometric losses are needed only during training. Since the classification head is linear, $g_2(\mathbf{u};\bm{\phi}_2)=C\mathbf{u}+\mathbf{c}$ with $C\in\mathbb{R}^{K\times m}$ and $\mathbf{c}\in\mathbb{R}^{K}$, the trained projection and head compose into a single affine map:
\begin{equation}
g_2\big(Wg_1(\mathcal{X};\bm{\phi}_1);\bm{\phi}_2\big)=(CW)\,g_1(\mathcal{X};\bm{\phi}_1)+\mathbf{c}.\label{fold}
\end{equation}
The product $CW\in\mathbb{R}^{K\times d}$ is computed once after training, and the deployed network is a backbone followed by a $K\times d$ linear head, exactly the architecture of the baseline in \cref{Fig_1}(a). The method therefore adds no parameters, FLOPs, memory or latency at inference; \cref{sec:cost} quantifies this together with the training-time overhead.

\section{Experiments}
\label{sec:experiments}
\noindent In this section, calligraphic script denotes the mini-batch estimates of the losses of \cref{sec:method}, which converge to the expected losses as the sample size increases.
\subsection{Projection Loss Ablation Study}
We conduct a small ablation study for our Projection Loss on the PACS dataset using a ResNet-18 backbone ($d=512$, $m=256$), following a leave-one-domain-out protocol with Sketch as the held-out test domain, as it represents the largest visual departure from the remaining domains. All results are averaged over three independent runs. We consider two regimes: a frozen backbone setting, where only $W$ and $g_2(\cdot;\bm{\phi}_2)$ are trained to isolate the effect of the proposed losses on a fixed embedding space, and a finetuned backbone setting, where all components are jointly optimized, representing the more practical setup.

\begin{table}[t]
\caption{Ablation study on the proposed loss terms evaluated on the Sketch domain of PACS. Resulting accuracies (\%) are averaged over three runs.}
\label{tab:ablation}
\vskip 0.15in
\begin{center}
\footnotesize
\begin{tabular}{lc}
\toprule
Method & Sketch \\
\midrule
Naive Baseline (Frozen ResNet-18) & 37.73 $\pm$ 1.5 \\
+ $\mathcal{L}_{\text{RANGE}}(\mathbf{w},\bm{\phi}_1)$ & 41.48 $\pm$ 1.1 \\
+ $\mathcal{L}_{\text{RANGE}}(\mathbf{w},\bm{\phi}_1)$ + $\mathcal{L}_{\text{NULL}}(\mathbf{w},\bm{\phi}_1)$ & \textbf{42.68} $\pm$ 1.4 \\
\midrule
Naive Baseline (Finetuned ResNet-18) & 69.81 $\pm$ 2.0 \\
+ $\mathcal{L}_{\text{RANGE}}(\mathbf{w},\bm{\phi}_1)$ & 72.87 $\pm$ 1.2 \\
+ $\mathcal{L}_{\text{RANGE}}(\mathbf{w},\bm{\phi}_1)$ + $\mathcal{L}_{\text{NULL}}(\mathbf{w},\bm{\phi}_1)$& \textbf{75.47} $\pm$ 1.3 \\
\bottomrule
\end{tabular}
\end{center}
\vskip -0.1in
\end{table}

\noindent In both regimes, the naive baseline consists of a ResNet-18 with the projection matrix $W$ and a classification head $g_2(.;\bm{\phi}_2)$ trained using only the cross-entropy loss $\mathcal{L}_{0}(\bm{\theta})$. We note that since $W$ is a linear layer with no non-linearity between it and $g_2(.;\bm{\phi}_2)$, the composite mapping $g_2(.;\bm{\phi}_2) \circ W$ is itself a linear classifier, and the augmented architecture is therefore expressively equivalent to the original. Any performance gains observed upon introducing the projection loss can thus be attributed entirely to the regularization effect of $\mathcal{L}_{\text{RANGE}}(\mathbf{w},\bm{\phi}_1)$ and $\mathcal{L}_{\text{NULL}}(\mathbf{w},\bm{\phi}_1)$, and not to any increase in model capacity. We train all configurations using SGD with a batch size of 32 for 20 epochs.

\noindent We first introduce $\mathcal{L}_{\text{RANGE}}(\mathbf{w},\bm{\phi}_1)$ alone, which penalizes within-class residuals in the row space of $W$, and observe a consistent improvement over the baseline in both regimes. We then additionally introduce $\mathcal{L}_{\text{NULL}}(\mathbf{w},\bm{\phi}_1)$, which enforces that class centroids are preserved in the row space of $W$, and observe a further improvement. The results are reported in \cref{tab:ablation}.

\subsection{DomainBed Evaluation}
\label{sec:domainbed}

We evaluate our method under the full DomainBed protocol~\cite{gulrajani2020search} on PACS, VLCS, Office-Home, and TerraIncognita, comparing against the fourteen baseline algorithms included in the DomainBed suite. We report PACS and Office-Home in this section; VLCS and TerraIncognita results are provided in Appendix~\AppDomainBed{} (Tables~\AppTabTrainVLCS--\AppTabLastTerra) due to space constraints. The baselines in \cref{tab:domainbed1,tab:domainbed4} are ERM \cite{vapnik1999overview}, IRM \cite{arjovsky2019invariant}, GroupDRO \cite{sagawa2019distributionally}, Mixup \cite{zhang2017mixup}, MLDG \cite{li2018learning}, CORAL \cite{sun2016deep}, MMD \cite{li2018domain}, DANN \cite{ganin2016domain}, CDANN \cite{li2018deep}, MTL \cite{blanchard2021domain}, SagNet \cite{nam2021reducing}, ARM \cite{zhang2021adaptive}, VREx \cite{krueger2021out}, and RSC \cite{huang2020self}. Our method builds directly on top of CORAL, augmenting it with the projection matrix $W$ and the projection losses $\mathcal{L}_{\text{RANGE}}(\mathbf{w},\bm{\phi}_1)$ and $\mathcal{L}_{\text{NULL}}(\mathbf{w},\bm{\phi}_1)$. Since $W$ composes linearly with the head, it adds no capacity, and the ablation of \cref{tab:ablation}, whose baseline includes $W$, attributes the gain to the two losses.

\paragraph{Implementation Details:}
We use a ResNet-50 backbone pretrained on ImageNet, producing $d = 2048$-dimensional feature vectors. The projection matrix $W \in \mathbb{R}^{m \times 2048}$ maps these features to an $m$-dimensional subspace, and the classification head $g_2(.;\bm{\phi}_2)$ operates on the projected representations. Since $\mathcal{L}_{\text{NULL}}(\mathbf{w},\bm{\phi}_1)$ requires only that the row space spans the $K$-dimensional centroid subspace, any $m \geq K$ is theoretically sufficient. We keep $m$ fixed at 256 instead of treating it as a searched hyperparameter, leaving the search space unchanged with respect to CORAL. The projection matrix $W$ is initialized orthogonally, which provides a well-conditioned starting point.

\noindent Class centroids are initialized via a full forward pass over the training set before training begins and maintained via an exponential moving average with momentum $\alpha = 0.99$. Since centroids are recomputed exactly every 300 steps, the EMA serves as a smooth intra-period interpolant rather than a long-term tracker, avoiding centroid drift in practice; the periodic recomputation adds negligible overhead to total training time. As with $m$, we exclude the projection loss weights from the DomainBed hyperparameter search and fix $\lambda_{\mathrm{range}} = \lambda_{\mathrm{null}} = 0.05$, leaving the search space unchanged with respect to CORAL.

\noindent We report results under two DomainBed model selection strategies: the leave-one-domain-out cross-validation criterion, reported here, and the training-domain validation set criterion, deferred to Appendix~\AppDomainBed{} (Tables~\AppTabTrainPACS{} and \AppTabTrainOH) due to space constraints, along with oracle (test-domain) model selection for PACS and Office-Home (Tables~\AppTabOraclePACS{} and \AppTabOracleOH) compared exclusively against CORAL. Baseline results are taken from the official DomainBed repository. We also compare against CI-TTA~\cite{lin2026class}, a recent test-time augmentation technique that builds on CORAL under the same protocol; since CI-TTA is orthogonal to the training procedure, it could in principle be combined with our method, which we leave to future work.

\begin{table}[t]
\caption{Test accuracy (\%) on PACS under the DomainBed protocol with leave-one-domain-out model selection. $^\dagger$CI-TTA results are taken directly from \citet{lin2026class} and do not include standard deviations, as these were not reported in the original paper.}
\label{tab:domainbed1}
\vskip 0.15in
\begin{center}
\footnotesize
\resizebox{\linewidth}{!}{%
\begin{tabular}{lccccc}
\toprule
Method & Art & Cartoon & Photo & Sketch & Avg \\
\midrule
ERM & 83.2 $\pm$ 1.3 & 76.8 $\pm$ 1.7 & \textbf{97.2} $\pm$ 0.3 & 74.8 $\pm$ 1.3 & 83.0 \\
IRM & 81.7 $\pm$ 2.4 & 77.0 $\pm$ 1.3 & 96.3 $\pm$ 0.2 & 71.1 $\pm$ 2.2 & 81.5 \\
GroupDRO & 84.4 $\pm$ 0.7 & 77.3 $\pm$ 0.8 & 96.8 $\pm$ 0.8 & 75.6 $\pm$ 1.4 & 83.5 \\
Mixup & 85.2 $\pm$ 1.9 & 77.0 $\pm$ 1.7 & 96.8 $\pm$ 0.8 & 73.9 $\pm$ 1.6 & 83.2 \\
MLDG & 81.4 $\pm$ 3.6 & 77.9 $\pm$ 2.3 & 96.2 $\pm$ 0.3 & 76.1 $\pm$ 2.1 & 82.9 \\
CORAL & 80.5 $\pm$ 2.8 & 74.5 $\pm$ 0.4 & 96.8 $\pm$ 0.3 & 78.6 $\pm$ 1.4 & 82.6 \\
MMD & 84.9 $\pm$ 1.7 & 75.1 $\pm$ 2.0 & 96.1 $\pm$ 0.9 & 76.5 $\pm$ 1.5 & 83.2 \\
DANN & 84.3 $\pm$ 2.8 & 72.4 $\pm$ 2.8 & 96.5 $\pm$ 0.8 & 70.8 $\pm$ 1.3 & 81.0 \\
CDANN & 78.3 $\pm$ 2.8 & 73.8 $\pm$ 1.6 & 96.4 $\pm$ 0.5 & 66.8 $\pm$ 5.5 & 78.8 \\
MTL & 85.6 $\pm$ 1.5 & 78.9 $\pm$ 0.6 & 97.1 $\pm$ 0.3 & 73.1 $\pm$ 2.7 & 83.7 \\
SagNet & 81.1 $\pm$ 1.9 & 75.4 $\pm$ 1.3 & 95.7 $\pm$ 0.9 & 77.2 $\pm$ 0.6 & 82.3 \\
ARM & 85.9 $\pm$ 0.3 & 73.3 $\pm$ 1.9 & 95.6 $\pm$ 0.4 & 72.1 $\pm$ 2.4 & 81.7 \\
VREx & 81.6 $\pm$ 4.0 & 74.1 $\pm$ 0.3 & 96.9 $\pm$ 0.4 & 72.8 $\pm$ 2.1 & 81.3 \\
RSC & 83.7 $\pm$ 1.7 & \textbf{82.9} $\pm$ 1.1 & 95.6 $\pm$ 0.7 & 68.1 $\pm$ 1.5 & 82.6 \\
\midrule
CORAL + CI-TTA$^\dagger$ & 85.96 & 81.42 & 97.03 & \textbf{82.51} & 86.73 \\
\midrule
Ours (+ CORAL) & \textbf{89.0} $\pm$ 0.4 & \textbf{82.9} $\pm$ 1.5 & 97.1 $\pm$ 0.2 & 81.5 $\pm$ 2.0 & \textbf{87.6} \\
\bottomrule
\end{tabular}
}
\end{center}
\vskip -0.1in
\end{table}

\paragraph{PACS Results:}
Under the leave-one-domain-out criterion, in \cref{tab:domainbed1}, our method achieves the best average accuracy of $\mathbf{87.6\%}$, outperforming all DomainBed baselines including CORAL (82.6\%), the strongest alignment-based baseline, and the reported accuracy of CORAL + CI-TTA~\cite{lin2026class} (86.73\%), despite the latter's $101\times$ inference compute (\cref{sec:cost}). Relative to CORAL, the largest gains are on Art ($\mathbf{89.0\%}$ vs. $80.5\%$) and Cartoon ($\mathbf{82.9\%}$ vs. $74.5\%$), with a smaller gain on Sketch ($81.5\%$ vs. $78.6\%$). Under the training-domain validation and oracle criteria (Appendix~\AppDomainBed), our method reaches $\mathbf{86.9\%}$ and $\mathbf{89.6\%}$ average accuracy respectively, versus $86.2\%$ and $87.1\%$ for CORAL, with the largest gains on Sketch ($\mathbf{84.0\%}$ vs. $78.8\%$ and $\mathbf{87.1\%}$ vs. $82.7\%$). A broader comparison against CI-TTA on additional baselines is provided in Appendix~\AppDomainBed{} (Tables~\AppTabCittaPACS{} and \AppTabCittaOH).

\begin{table}[t]
\caption{Test accuracy (\%) on Office-Home under the DomainBed protocol with leave-one-domain-out model selection. $^\dagger$CI-TTA results are taken directly from \citet{lin2026class} and do not include standard deviations, as these were not reported in the original paper.}
\label{tab:domainbed4}
\vskip 0.15in
\begin{center}
\footnotesize
\resizebox{\linewidth}{!}{%
\begin{tabular}{lccccc}
\toprule
Method & Art & Clipart & Product & Real World & \textbf{Avg} \\
\midrule
ERM & 61.1 $\pm$ 0.9 & 50.7 $\pm$ 0.6 & 74.6 $\pm$ 0.3 & 76.4 $\pm$ 0.6 & 65.7 \\
IRM & 58.2 $\pm$ 1.2 & 51.6 $\pm$ 1.2 & 73.3 $\pm$ 2.2 & 74.1 $\pm$ 1.7 & 64.3 \\
GroupDRO & 59.9 $\pm$ 0.4 & 51.0 $\pm$ 0.4 & 73.7 $\pm$ 0.3 & 76.0 $\pm$ 0.2 & 65.2 \\
Mixup & 61.4 $\pm$ 0.5 & 53.0 $\pm$ 0.3 & 75.8 $\pm$ 0.2 & 77.7 $\pm$ 0.3 & 67.0 \\
MLDG & 60.5 $\pm$ 1.4 & 51.9 $\pm$ 0.2 & 74.4 $\pm$ 0.6 & 77.6 $\pm$ 0.4 & 66.1 \\
CORAL & 64.5 $\pm$ 0.8 & 54.8 $\pm$ 0.2 & 76.6 $\pm$ 0.3 & 78.1 $\pm$ 0.2 & 68.5 \\
MMD & 60.8 $\pm$ 0.7 & 53.7 $\pm$ 0.5 & 50.2 $\pm$ 19.9 & 76.0 $\pm$ 0.7 & 60.2 \\
DANN & 60.2 $\pm$ 1.3 & 52.2 $\pm$ 0.9 & 71.3 $\pm$ 2.0 & 76.0 $\pm$ 0.6 & 64.9 \\
CDANN & 58.7 $\pm$ 2.9 & 49.0 $\pm$ 2.1 & 73.6 $\pm$ 1.0 & 76.0 $\pm$ 1.1 & 64.3 \\
MTL & 59.1 $\pm$ 0.3 & 52.1 $\pm$ 1.2 & 74.7 $\pm$ 0.4 & 77.0 $\pm$ 0.6 & 65.7 \\
SagNet & 63.0 $\pm$ 0.8 & 54.0 $\pm$ 0.3 & 76.6 $\pm$ 0.3 & 76.8 $\pm$ 0.4 & 67.6 \\
ARM & 58.7 $\pm$ 0.8 & 49.8 $\pm$ 1.1 & 73.1 $\pm$ 0.5 & 75.9 $\pm$ 0.1 & 64.4 \\
VREx & 57.6 $\pm$ 3.4 & 51.3 $\pm$ 1.3 & 74.9 $\pm$ 0.2 & 75.8 $\pm$ 0.7 & 64.9 \\
RSC & 61.6 $\pm$ 1.0 & 51.1 $\pm$ 0.8 & 74.8 $\pm$ 1.1 & 75.7 $\pm$ 0.9 & 65.8 \\
\midrule
CORAL + CI-TTA$^\dagger$ & \textbf{67.87} & 56.84 & 78.51 & 80.17 & 70.85 \\
\midrule
Ours (+ CORAL) & 67.0 $\pm$ 0.6 & \textbf{59.9} $\pm$ 0.3 & \textbf{80.5} $\pm$ 0.2 & \textbf{82.0} $\pm$ 0.2 & \textbf{72.3} \\
\bottomrule
\end{tabular}
}
\end{center}
\vskip -0.25in
\end{table}

\paragraph{Office-Home Results:}
Under the leave-one-domain-out criterion, in \cref{tab:domainbed4}, our method achieves the best average accuracy of $\mathbf{72.3\%}$, outperforming all DomainBed baselines including CORAL ($68.5\%$, $+3.8$ points) and the reported accuracy of CORAL + CI-TTA~\cite{lin2026class} ($70.85\%$), despite the latter's $101\times$ inference compute (\cref{sec:cost}). Strong gains are observed across all four domains, most pronounced on Clipart ($\mathbf{59.9\%}$ vs. $54.8\%$), Product ($\mathbf{80.5\%}$ vs. $78.51\%$ for CI-TTA), and Real World ($\mathbf{82.0\%}$ vs. $78.1\%$). Oracle selection (Appendix~\AppDomainBed) reinforces this: $\mathbf{73.0\%}$ vs. $68.4\%$ for CORAL, a $4.6$-point gain. Together with the PACS results, these findings show the proposed geometric regularization generalizes effectively to the larger, fine-grained label space of Office-Home.

\paragraph{Recent Methods:}
The recent methods of \cref{sec:related} report training-domain validation, so their reported accuracies, under differing protocols, are listed in Appendix~\AppDomainBed{} (Tables~\AppTabTrainPACS, \AppTabTrainOH, \AppTabTrainVLCS{} and \AppTabTrainTerra). Our accuracy is comparable to theirs: the highest on Office-Home (72.9\% vs. 72.1\%) and within 1.4 points of the best on PACS and VLCS. On TerraIncognita, whose shift arises from background and camera placement rather than style (Appendix~\AppDomainBed), it is on par with mDSDI, GGA and Arith (48.1–48.5\%) and behind SFT, GENIE and HR-Mixout. Unlike these methods, which change the optimizer, the gradients or the fine-tuning procedure, or train an extra network, ours adds one loss term to CORAL at about $1.5\%$ of a training step (\cref{sec:cost}).

\subsection{Deployment and Training Cost}
\label{sec:cost}

We measure the cost of the method on a single NVIDIA RTX 3080 with PyTorch, in fp32 at $224\times224$ resolution, using the DomainBed ResNet-50 networks and the PACS label space ($K=7$); \cref{tab:cost} summarizes the results.

\begin{table}[t]
\caption{Inference and training cost on one RTX 3080 (fp32, $224\times224$, ResNet-50). Inference uses the PACS head; latency is measured at batch size 1 and throughput at batch size 64. CI-TTA evaluates 100 deformed variants plus the original image, batched; the cost of generating the deformations is not included. $^\ast$After folding, the two are the same network. Training: full update including the optimizer step, 3 source domains $\times$ 32 images, median of 5 runs; percentages are computed from the unrounded medians.}
\label{tab:cost}
\vskip 0.15in
\begin{center}
\footnotesize
\resizebox{\linewidth}{!}{%
\begin{tabular}{lcccc}
\toprule
Inference & Params (M) & GFLOPs & Latency (ms) & Images/s \\
\midrule
CORAL / Ours (folded)$^\ast$ & 23.52 & 8.17 & 2.2 & 1272 \\
CORAL + CI-TTA & 23.52 & 825.6 & 77.5 & 12.9 \\
\midrule
Training step & \multicolumn{2}{c}{$K=7$} & \multicolumn{2}{c}{$K=65$} \\
\midrule
CORAL & \multicolumn{2}{c}{224 ms} & \multicolumn{2}{c}{220 ms} \\
Ours, naive & \multicolumn{2}{c}{262 ms ($+17.0\%$)} & \multicolumn{2}{c}{350 ms ($+58.9\%$)} \\
Ours, optimized & \multicolumn{2}{c}{228 ms ($+1.6\%$)} & \multicolumn{2}{c}{223 ms ($+1.4\%$)} \\
\bottomrule
\end{tabular}}
\end{center}
\vskip -0.1in
\end{table}

\paragraph{Inference:} After folding (\cref{fold}), the deployed model and the CORAL baseline are the same network: $23.52$M parameters and $8.17$ GFLOPs per image, with a batch-1 latency of $2.2$ ms and a throughput of $1{,}272$ images/s. Folding is exact up to floating-point rounding: the maximum absolute difference between the logits of the trained and the folded model is $5\times10^{-7}$. CORAL + CI-TTA evaluates the same network on 101 views per image \cite{lin2026class}, which costs $825.6$ GFLOPs and $77.5$ ms per image and limits throughput to $12.9$ images/s, even with the 101 views batched and without counting the generation of the deformations. Our method exceeds its reported average accuracy on both PACS and Office-Home (\cref{tab:domainbed1,tab:domainbed4}) at $1/101$ of its inference compute.

\paragraph{Training:} The range loss, the null loss and the centroid update operate on per-(domain, class) statistics, and how these statistics are computed determines the training overhead. A naive implementation loops over the (domain, class) pairs and branches on whether each class is present in the batch and whether its centroid has been initialized. Every such branch reads a value back from the GPU, so the number of host-device synchronizations per step is proportional to the number of (domain, class) pairs, and the overhead grows with the number of classes: $+17.0\%$ for $K=7$ and $+58.9\%$ for $K=65$, the Office-Home label space (\cref{tab:cost}). Our optimized implementation computes all per-(domain, class) sums and counts with scatter-add operations, replaces every branch, including the periodic centroid recomputation, with masked arithmetic, and solves the $m\times m$ system without a status check, which is safe because $WW^T+\epsilon I$ is positive definite. The geometric terms then run as a fixed sequence of GPU kernels with no host-device synchronization, which we verified with the synchronization debug mode of PyTorch, and they are numerically identical to the naive version: in double precision, losses, gradients and centroids agree to within $2\times10^{-14}$ over 320 steps. The overhead drops to $+1.6\%$ for $K=7$ and $+1.4\%$ for $K=65$; timed in isolation, the geometric terms take $2.8$ ms per step for both label spaces, and peak memory increases by $0.01$ GiB. For $K=7$, the projection adds $0.51$M parameters during training, all of which are removed by folding.

\subsection{Evaluation on Frozen Foundation Model Embeddings}
\label{sec:dinov3}

\noindent To assess whether the proposed geometric regularization is useful beyond backbones trained end-to-end, we evaluate our method on top of embeddings extracted from a frozen, pretrained DINOv3~\cite{simeoni2025dinov3} ViT-B/16, using its CLS token as the $d=768$-dimensional embedding. Embeddings are extracted once for the entire dataset prior to training, and centroids once per run. CORAL (\cref{coral}) acts on the backbone features $\mathcal{Z}(\bm{\phi}_1)$, which are constant when $\bm{\phi}_1$ is frozen, so it contributes no gradient and is not applicable in this setting. We therefore compare against a carefully crafted linear-probe ERM baseline (\textit{EmbeddingERM}), consisting of a linear classification head trained directly on the frozen embeddings with cross-entropy loss, against our method (\textit{RangeNullProbe}), which additionally learns the projection matrix $W$ and applies $\mathcal{L}_{\text{RANGE}}(\mathbf{w},\bm{\phi}_1)$ and $\mathcal{L}_{\text{NULL}}(\mathbf{w},\bm{\phi}_1)$ on top of the same frozen features. This comparison isolates the geometric losses, since the two methods differ only in $W$ and the two loss terms. Both methods follow the full DomainBed protocol, including hyperparameter search and all three model selection criteria, across PACS, VLCS, Office-Home, and TerraIncognita; for RangeNullProbe, unlike in \cref{sec:domainbed}, the search also covers $m$, $\lambda_{\rm{range}}$ and $\lambda_{\rm{null}}$. \cref{tab:dinov3} reports average accuracy under the leave-one-domain-out criterion; per-domain breakdowns, with their spread over three trials, and results under the remaining two selection criteria are provided in Appendix~\AppFrozen. As discussed in \cref{sec:related}, this setting matches a common deployment pattern, and its cost is correspondingly small: on each of the four datasets, the complete DomainBed protocol for RangeNullProbe, 600 runs per dataset (20 hyperparameter draws, 3 trials and 10 train/test splits), runs on CPU, with a median of 4 to 9 s per run and under two hours of training time per dataset in total.
\begin{table}[t]
\caption{Test accuracy (\%) on frozen DINOv3~\cite{simeoni2025dinov3} embeddings under the DomainBed protocol with leave-one-domain-out model selection.}
\label{tab:dinov3}
\begin{center}
\footnotesize
\resizebox{\linewidth}{!}{%
\begin{tabular}{lccccc}
\toprule
Method & PACS & VLCS & Office-Home & TerraInc. & Avg \\
\midrule
EmbeddingERM & 92.5 & 76.6 & 86.5 & 54.8 & 77.6 \\
RangeNullProbe (Ours) & \textbf{94.7} & \textbf{77.4} & \textbf{86.7} & \textbf{56.0} & \textbf{78.7} \\
\bottomrule
\end{tabular}
}
\end{center}
\end{table}
\noindent Under leave-one-domain-out selection, RangeNullProbe improves on all four benchmarks, raising the average from $77.6\%$ to $\mathbf{78.7\%}$. The largest gain is on PACS, $2.2$ points ($\mathbf{94.7\%}$ vs. $92.5\%$, removing $29\%$ of the linear probe's errors), followed by TerraIncognita with $1.2$ ($\mathbf{56.0\%}$ vs. $54.8\%$) and VLCS with $0.8$ ($\mathbf{77.4\%}$ vs. $76.6\%$); on Office-Home, which is largely photographic and already near saturation, it adds $0.2$ ($\mathbf{86.7\%}$ vs. $86.5\%$). The gains span both kinds of shift: on PACS and VLCS the domains differ chiefly in rendering style, exactly the within-class variation $\mathcal{L}_{\text{RANGE}}(\mathbf{w},\bm{\phi}_1)$ is designed to absorb, while on TerraIncognita the shift is photometric and positional, and the constraint improves on the probe there as well. A jointly-trained backbone can reshape the representation around a regularizer; freezing it tests the geometric assumption on its own terms, and the gains on PACS, TerraIncognita and VLCS indicate that it holds on the pretrained representation as given.

\section{Conclusion}
\label{sec:conclusion}
We presented a method for Domain Generalization that augments the CORAL alignment objective with a learned linear projection \(W\) and two complementary loss terms: the range loss suppresses within-class residual variation in the row space of \(W\), and the null loss anchors class centroids within it. The projection folds into the head after training, so the deployed model costs exactly as much as the baseline at inference, while the training-time terms add about $1.5\%$ to a training step. Under the full DomainBed protocol, our method outperforms all evaluated baselines on PACS, VLCS, and Office-Home, and on frozen DINOv3 embeddings it improves over an ERM linear probe on all four benchmarks under leave-one-domain-out selection. A natural direction for future work is a learned nonlinear projection that can follow curved subspaces.

\bibliography{main}
\bibliographystyle{mlsys2025}

\section*{AI Usage Disclosure}
Generative AI tools (Anthropic's Claude) were used in two limited capacities. First, for editing the manuscript, improving the wording and clarity of text written by the authors.
Second, for code generation in the frozen-embedding experiments of \cref{sec:dinov3}: since no DomainBed-style implementation of a frozen foundation-model evaluation was available, AI assistance was used to adapt these experiments to the DomainBed codebase and protocol, namely embedding extraction from the frozen DINOv3 backbone, implementing the EmbeddingERM and RangeNullProbe algorithms within the DomainBed framework, and running them under its hyperparameter search and model selection criteria. AI tools were not used for ideation, for the design of the proposed method%
, for literature search, or for data generation.
All AI-assisted text and code were reviewed by the authors, who take full responsibility for the content of this paper.

\clearpage
\section*{Appendix}
This appendix provides additional experimental results that complement the main text. Specifically, we report DomainBed evaluation results under the training-domain validation and oracle (test-domain) model selection criteria for PACS and Office-Home, and under all three criteria for VLCS and TerraIncognita, which were omitted from the main text due to page constraints; the training-domain validation tables also list, for reference, the accuracies reported by the recent methods discussed in the related work. We also provide full per-domain breakdowns and results under all three model selection criteria for our evaluation on frozen DINOv3~\cite{simeoni2025dinov3} embeddings, only a leave-one-domain-out summary of which appears in the main text. These results corroborate the findings reported in the main text: on frozen embeddings, our method improves over the linear-probe baseline on PACS, VLCS and TerraIncognita under every selection criterion, while on Office-Home the two are within $0.2$ points of each other.

\FloatBarrier

\appendix
\counterwithin*{table}{section}
\renewcommand{\thetable}{\thesection\arabic{table}}
\renewcommand{\theHtable}{\thesection.\arabic{table}}
\section{DomainBed Evaluation}
\label{sec:app_domainbed}

Citations for the DomainBed baseline methods are given in Section~\SecDomainBed{}. All results in this section use the DomainBed ResNet-50 backbone.

\begin{table}[t]
\caption{Test accuracy (\%) on PACS under the DomainBed protocol with training-domain validation model selection. Bold marks the best result among the DomainBed baselines and our method. The bottom block lists, for reference, recent methods evaluated with ResNet-50 and training-domain validation, with the accuracies reported by their authors: mDSDI~\cite{bui2021exploiting}, GGA~\cite{ballas2025gradient}, Arith~\cite{wang2025balanced}, SFT~\cite{li2025seeking}, GENIE~\cite{cho2025one} and HR-Mixout~\cite{aminbeidokhti2026high}; their training and hyperparameter-search protocols vary and are not identical to ours.}
\label{tab:domainbed2}
\vskip 0.1in
\begin{center}
\footnotesize
\resizebox{\linewidth}{!}{%
\begin{tabular}{lccccc}
\toprule
Method & Art & Cartoon & Photo & Sketch & Avg \\
\midrule
ERM & 84.7 $\pm$ 0.4 & \textbf{80.8} $\pm$ 0.6 & 97.2 $\pm$ 0.3 & 79.3 $\pm$ 1.0 & 85.5 \\
IRM & 84.8 $\pm$ 1.3 & 76.4 $\pm$ 1.1 & 96.7 $\pm$ 0.6 & 76.1 $\pm$ 1.0 & 83.5 \\
GroupDRO & 83.5 $\pm$ 0.9 & 79.1 $\pm$ 0.6 & 96.7 $\pm$ 0.3 & 78.3 $\pm$ 2.0 & 84.4 \\
Mixup & 86.1 $\pm$ 0.5 & 78.9 $\pm$ 0.8 & \textbf{97.6} $\pm$ 0.1 & 75.8 $\pm$ 1.8 & 84.6 \\
MLDG & 85.5 $\pm$ 1.4 & 80.1 $\pm$ 1.7 & 97.4 $\pm$ 0.3 & 76.6 $\pm$ 1.1 & 84.9 \\
CORAL & \textbf{88.3} $\pm$ 0.2 & 80.0 $\pm$ 0.5 & 97.5 $\pm$ 0.3 & 78.8 $\pm$ 1.3 & 86.2 \\
MMD & 86.1 $\pm$ 1.4 & 79.4 $\pm$ 0.9 & 96.6 $\pm$ 0.2 & 76.5 $\pm$ 0.5 & 84.6 \\
DANN & 86.4 $\pm$ 0.8 & 77.4 $\pm$ 0.8 & 97.3 $\pm$ 0.4 & 73.5 $\pm$ 2.3 & 83.6 \\
CDANN & 84.6 $\pm$ 1.8 & 75.5 $\pm$ 0.9 & 96.8 $\pm$ 0.3 & 73.5 $\pm$ 0.6 & 82.6 \\
MTL & 87.5 $\pm$ 0.8 & 77.1 $\pm$ 0.5 & 96.4 $\pm$ 0.8 & 77.3 $\pm$ 1.8 & 84.6 \\
SagNet & 87.4 $\pm$ 1.0 & 80.7 $\pm$ 0.6 & 97.1 $\pm$ 0.1 & 80.0 $\pm$ 0.4 & 86.3 \\
ARM & 86.8 $\pm$ 0.6 & 76.8 $\pm$ 0.5 & 97.4 $\pm$ 0.3 & 79.3 $\pm$ 1.2 & 85.1 \\
VREx & 86.0 $\pm$ 1.6 & 79.1 $\pm$ 0.6 & 96.9 $\pm$ 0.5 & 77.7 $\pm$ 1.7 & 84.9 \\
RSC & 85.4 $\pm$ 0.8 & 79.7 $\pm$ 1.8 & \textbf{97.6} $\pm$ 0.3 & 78.2 $\pm$ 1.2 & 85.2 \\
\midrule
Ours (+ CORAL) & 86.7 $\pm$ 1.0 & 80.2 $\pm$ 0.9 & 96.8 $\pm$ 0.2 & \textbf{84.0} $\pm$ 1.7 & \textbf{86.9} \\
\midrule
\multicolumn{6}{l}{\textit{Recent methods, as reported by their authors}} \\
mDSDI & 87.7 $\pm$ 0.4 & 80.4 $\pm$ 0.7 & 98.1 $\pm$ 0.3 & 78.4 $\pm$ 1.2 & 86.2 \\
GGA & 86.5 $\pm$ 1.8 & 81.2 $\pm$ 3.0 & 97.1 $\pm$ 0.9 & 80.8 $\pm$ 0.9 & 86.4 \\
Arith & 85.9 $\pm$ 0.5 & 81.3 $\pm$ 1.0 & 97.1 $\pm$ 0.5 & 81.8 $\pm$ 1.0 & 86.5 \\
SFT & 90.1 $\pm$ 0.3 & 80.3 $\pm$ 1.0 & 98.6 $\pm$ 0.2 & 84.3 $\pm$ 1.4 & 88.3 \\
GENIE & 88.7 $\pm$ 0.7 & 82.8 $\pm$ 1.3 & 98.5 $\pm$ 0.1 & 81.3 $\pm$ 0.4 & 87.8 \\
HR-Mixout & 91.1 $\pm$ 0.1 & 83.5 $\pm$ 0.2 & 99.2 $\pm$ 0.0 & 79.3 $\pm$ 0.5 & 88.3 \\
\bottomrule
\end{tabular}
}
\end{center}
\vskip -0.29in
\end{table}

\begin{table}[t]
\caption{Test accuracy (\%) on PACS under the DomainBed protocol with oracle (test-domain) model selection.}
\label{tab:domainbed3}
\vskip 0.1in
\begin{center}
\footnotesize
\resizebox{\linewidth}{!}{%
\begin{tabular}{lccccc}
\toprule
Method & Art & Cartoon & Photo & Sketch & Avg \\
\midrule
CORAL & 86.6 $\pm$ 0.8 & 81.8 $\pm$ 0.9 & 97.1 $\pm$ 0.5 & 82.7 $\pm$ 0.6 & 87.1 \\
Ours (+ CORAL) & \textbf{89.6} $\pm$ 0.8 & \textbf{83.6} $\pm$ 0.8 & \textbf{98.0} $\pm$ 0.2 & \textbf{87.1} $\pm$ 0.3 & \textbf{89.6} \\
\bottomrule
\end{tabular}
}
\end{center}
\vskip -0.29in
\end{table}

\paragraph{PACS Results:}
Under the training-domain validation set criterion, our method achieves an average accuracy of $\mathbf{86.9\%}$, outperforming all DomainBed baselines including SagNet ($86.3\%$), the strongest baseline, by a margin of $0.6$ percentage points. The most significant gains are observed on the Sketch domain ($\mathbf{84.0\%}$ vs. $80.0\%$). This is consistent with the ablation results reported in the main text, and further supports the interpretation that the geometric constraints imposed by $\mathcal{L}_{\mathrm{range}}$ and $\mathcal{L}_{\mathrm{null}}$ are particularly effective under large perceptual domain shift. Under the leave-one-domain-out validation set criterion, comparing to CI-TTA, our method achieves an average accuracy of 87.6\%, surpassing all CI-TTA-augmented baselines including the strongest, Mixup + CI-TTA (87.07\%), by 0.5 percentage points. Notably, our gains are driven primarily by Art and Cartoon, where we outperform all competitors, while on Sketch we remain competitive with CORAL + CI-TTA (81.5\% vs. 82.51\%), despite not employing any test-time adaptation.

\begin{table}[t]
\caption{Test accuracy (\%) on PACS under the DomainBed protocol with leave-one-domain-out model selection. Results for all methods other than ours are taken directly from \citet{lin2026class}.}
\label{tab:citta1}
\vskip 0.1in
\begin{center}
\footnotesize
\resizebox{\linewidth}{!}{%
\begin{tabular}{lccccc}
\toprule
Method & Art & Cartoon & Photo & Sketch & Avg \\
\midrule
ERM + CI-TTA & 86.77 & 79.33 & 98.00 & 80.43 & 86.13 \\
DANN + CI-TTA & 86.23 & 80.13 & 98.08 & 80.49 & 86.23 \\
RSC + CI-TTA & 87.79 & 79.35 & \textbf{98.14} & 79.51 & 86.20 \\
VREx + CI-TTA & 86.72 & 78.97 & 98.04 & 79.74 & 85.87 \\
Mixup + CI-TTA & 87.96 & 82.05 & 97.13 & 81.12 & 87.07 \\
CORAL + CI-TTA & 85.96 & 81.42 & 97.03 & \textbf{82.51} & 86.73 \\
\midrule
Ours (+ CORAL) & \textbf{89.0} $\pm$ 0.4 & \textbf{82.9} $\pm$ 1.5 & 97.1 $\pm$ 0.2 & 81.5 $\pm$ 2.0 & \textbf{87.6} \\
\bottomrule
\end{tabular}
}
\end{center}
\vskip -0.29in
\end{table}

\begin{table}[t]
\caption{Test accuracy (\%) on Office-Home under the DomainBed protocol with leave-one-domain-out model selection. Results for all methods other than ours are taken directly from \citet{lin2026class}.}
\label{tab:citta2}
\vskip 0.1in
\begin{center}
\footnotesize
\resizebox{\linewidth}{!}{%
\begin{tabular}{lccccc}
\toprule
Method & Art & Clipart & Product & Real World & \textbf{Avg} \\
\midrule
ERM + CI-TTA & 66.53 & 55.40 & 78.53 & 80.13 & 70.14 \\
DANN + CI-TTA & 65.84 & 54.80 & 78.57 & 80.04 & 69.81 \\
RSC + CI-TTA & 67.12 & 55.26 & 77.74 & 79.97 & 70.02 \\
VREx + CI-TTA & 66.68 & 56.10 & 78.83 & 80.38 & 70.50 \\
Mixup + CI-TTA & \textbf{68.36} & 57.94 & 77.92 & 79.68 & 71.01 \\
CORAL + CI-TTA & 67.87 & 56.84 & 78.51 & 80.17 & 70.85 \\
\midrule
Ours (+ CORAL) & 67.0 $\pm$ 0.6 & \textbf{59.9} $\pm$ 0.3 & \textbf{80.5} $\pm$ 0.2 & \textbf{82.0} $\pm$ 0.2 & \textbf{72.3} \\
\bottomrule
\end{tabular}
}
\end{center}
\vskip -0.29in
\end{table}

\begin{table}[t]
\caption{Test accuracy (\%) on Office-Home under the DomainBed protocol with training-domain validation model selection. Bold and the bottom block of recent methods are as in \cref{tab:domainbed2}.}
\label{tab:domainbed5}
\vskip 0.1in
\begin{center}
\footnotesize
\resizebox{\linewidth}{!}{%
\begin{tabular}{lccccc}
\toprule
Method & Art & Clipart & Product & Real World & \textbf{Avg} \\
\midrule
ERM & 61.3 $\pm$ 0.7 & 52.4 $\pm$ 0.3 & 75.8 $\pm$ 0.1 & 76.6 $\pm$ 0.3 & 66.5 \\
IRM & 58.9 $\pm$ 2.3 & 52.2 $\pm$ 1.6 & 72.1 $\pm$ 2.9 & 74.0 $\pm$ 2.5 & 64.3 \\
GroupDRO & 60.4 $\pm$ 0.7 & 52.7 $\pm$ 1.0 & 75.0 $\pm$ 0.7 & 76.0 $\pm$ 0.7 & 66.0 \\
Mixup & 62.4 $\pm$ 0.8 & 54.8 $\pm$ 0.6 & 76.9 $\pm$ 0.3 & 78.3 $\pm$ 0.2 & 68.1 \\
MLDG & 61.5 $\pm$ 0.9 & 53.2 $\pm$ 0.6 & 75.0 $\pm$ 1.2 & 77.5 $\pm$ 0.4 & 66.8 \\
CORAL & 65.3 $\pm$ 0.4 & 54.4 $\pm$ 0.5 & 76.5 $\pm$ 0.1 & 78.4 $\pm$ 0.5 & 68.7 \\
MMD & 60.4 $\pm$ 0.2 & 53.3 $\pm$ 0.3 & 74.3 $\pm$ 0.1 & 77.4 $\pm$ 0.6 & 66.3 \\
DANN & 59.9 $\pm$ 1.3 & 53.0 $\pm$ 0.3 & 73.6 $\pm$ 0.7 & 76.9 $\pm$ 0.5 & 65.9 \\
CDANN & 61.5 $\pm$ 1.4 & 50.4 $\pm$ 2.4 & 74.4 $\pm$ 0.9 & 76.6 $\pm$ 0.8 & 65.8 \\
MTL & 61.5 $\pm$ 0.7 & 52.4 $\pm$ 0.6 & 74.9 $\pm$ 0.4 & 76.8 $\pm$ 0.4 & 66.4 \\
SagNet & 63.4 $\pm$ 0.2 & 54.8 $\pm$ 0.4 & 75.8 $\pm$ 0.4 & 78.3 $\pm$ 0.3 & 68.1 \\
ARM & 58.9 $\pm$ 0.8 & 51.0 $\pm$ 0.5 & 74.1 $\pm$ 0.1 & 75.2 $\pm$ 0.3 & 64.8 \\
VREx & 60.7 $\pm$ 0.9 & 53.0 $\pm$ 0.9 & 75.3 $\pm$ 0.1 & 76.6 $\pm$ 0.5 & 66.4 \\
RSC & 60.7 $\pm$ 1.4 & 51.4 $\pm$ 0.3 & 74.8 $\pm$ 1.1 & 75.1 $\pm$ 1.3 & 65.5 \\
\midrule
Ours (+ CORAL) & \textbf{67.8} $\pm$ 0.1 & \textbf{61.2} $\pm$ 0.4 & \textbf{80.7} $\pm$ 0.2 & \textbf{82.0} $\pm$ 0.1 & \textbf{72.9} \\
\midrule
\multicolumn{6}{l}{\textit{Recent methods, as reported by their authors}} \\
mDSDI & 68.1 $\pm$ 0.3 & 52.1 $\pm$ 0.4 & 76.0 $\pm$ 0.2 & 80.4 $\pm$ 0.2 & 69.2 \\
GGA & 61.7 $\pm$ 0.1 & 52.5 $\pm$ 0.5 & 77.1 $\pm$ 1.3 & 77.0 $\pm$ 0.1 & 67.0 \\
Arith & 64.6 $\pm$ 0.8 & 55.3 $\pm$ 0.9 & 78.3 $\pm$ 0.4 & 79.4 $\pm$ 0.6 & 69.4 \\
SFT & 65.8 $\pm$ 0.3 & 58.8 $\pm$ 0.3 & 78.3 $\pm$ 0.4 & 80.6 $\pm$ 0.2 & 70.9 \\
GENIE & 66.2 $\pm$ 0.5 & 55.0 $\pm$ 0.4 & 77.5 $\pm$ 0.4 & 80.0 $\pm$ 0.5 & 69.7 \\
HR-Mixout & 71.1 $\pm$ 0.7 & 54.2 $\pm$ 0.4 & 80.0 $\pm$ 0.1 & 83.3 $\pm$ 0.1 & 72.1 \\
\bottomrule
\end{tabular}
}
\end{center}
\vskip -0.29in
\end{table}

\begin{table}[t]
\caption{Test accuracy (\%) on Office-Home under the DomainBed protocol with oracle (test-domain) model selection.}
\label{tab:domainbed6}
\vskip 0.1in
\begin{center}
\footnotesize
\resizebox{\linewidth}{!}{%
\begin{tabular}{lccccc}
\toprule
Method & Art & Clipart & Product & Real World & \textbf{Avg} \\
\midrule
CORAL & 64.8 $\pm$ 0.8 & 54.1 $\pm$ 0.9 & 76.5 $\pm$ 0.4 & 78.2 $\pm$ 0.4 & 68.4 \\
Ours (+ CORAL) & \textbf{67.9} $\pm$ 0.4 & \textbf{61.6} $\pm$ 0.3 & \textbf{80.5} $\pm$ 0.1 & \textbf{82.2} $\pm$ 0.2 & \textbf{73.0} \\
\bottomrule
\end{tabular}
}
\end{center}
\vskip -0.1in
\end{table}

\paragraph{Office-Home Results:}
Under the training-domain validation set criterion, our method achieves an average accuracy of $\mathbf{72.9\%}$, outperforming all DomainBed baselines including CORAL ($68.7\%$), the strongest alignment-based baseline, by a margin of $4.2$ percentage points. Substantial gains are observed across all four domains, with the most notable improvements on Clipart ($\mathbf{61.2\%}$ vs. $54.4\%$ for CORAL) and Real World ($\mathbf{82.0\%}$ vs $78.4\%$ for CORAL). These results demonstrate that the geometric constraints imposed by $\mathcal{L}_{\mathrm{range}}$ and $\mathcal{L}_{\mathrm{null}}$ generalize effectively beyond large perceptual domain shifts, yielding consistent improvements also in the finer-grained, larger label space setting of Office-Home. Comparing to CI-TTA, our method achieves 72.3\% average accuracy, outperforming all CI-TTA-augmented baselines by at least 1.3 percentage points over the strongest competitor, Mixup + CI-TTA (71.01\%). The improvements are particularly pronounced on Clipart, Product, and Real World, demonstrating that the geometric structure enforced during training alone can yield stronger generalization than post-hoc test-time adaptation applied on top of conventional domain generalization methods.

\begin{table}[t]
\caption{Test accuracy (\%) on VLCS under the DomainBed protocol with training-domain validation model selection. Bold and the bottom block of recent methods are as in \cref{tab:domainbed2}.}
\label{tab:domainbed_vlcs}
\vskip 0.1in
\begin{center}
\footnotesize
\resizebox{\linewidth}{!}{%
\begin{tabular}{lccccc}
\toprule
Method & C & L & S & V & \textbf{Avg} \\
\midrule
ERM & 97.7 $\pm$ 0.4 & 64.3 $\pm$ 0.9 & 73.4 $\pm$ 0.5 & 74.6 $\pm$ 1.3 & 77.5 \\
IRM & 98.6 $\pm$ 0.1 & 64.9 $\pm$ 0.9 & 73.4 $\pm$ 0.6 & 77.3 $\pm$ 0.9 & 78.5 \\
GroupDRO & 97.3 $\pm$ 0.3 & 63.4 $\pm$ 0.9 & 69.5 $\pm$ 0.8 & 76.7 $\pm$ 0.7 & 76.7 \\
Mixup & 98.3 $\pm$ 0.6 & 64.8 $\pm$ 1.0 & 72.1 $\pm$ 0.5 & 74.3 $\pm$ 0.8 & 77.4 \\
MLDG & 97.4 $\pm$ 0.2 & 65.2 $\pm$ 0.7 & 71.0 $\pm$ 1.4 & 75.3 $\pm$ 1.0 & 77.2 \\
CORAL & 98.3 $\pm$ 0.1 & \textbf{66.1} $\pm$ 1.2 & 73.4 $\pm$ 0.3 & 77.5 $\pm$ 1.2 & 78.8 \\
MMD & 97.7 $\pm$ 0.1 & 64.0 $\pm$ 1.1 & 72.8 $\pm$ 0.2 & 75.3 $\pm$ 3.3 & 77.5 \\
DANN & 99.0 $\pm$ 0.3 & 65.1 $\pm$ 1.4 & 73.1 $\pm$ 0.3 & 77.2 $\pm$ 0.6 & 78.6 \\
CDANN & 97.1 $\pm$ 0.3 & 65.1 $\pm$ 1.2 & 70.7 $\pm$ 0.8 & 77.1 $\pm$ 1.5 & 77.5 \\
MTL & 97.8 $\pm$ 0.4 & 64.3 $\pm$ 0.3 & 71.5 $\pm$ 0.7 & 75.3 $\pm$ 1.7 & 77.2 \\
SagNet & 97.9 $\pm$ 0.4 & 64.5 $\pm$ 0.5 & 71.4 $\pm$ 1.3 & 77.5 $\pm$ 0.5 & 77.8 \\
ARM & 98.7 $\pm$ 0.2 & 63.6 $\pm$ 0.7 & 71.3 $\pm$ 1.2 & 76.7 $\pm$ 0.6 & 77.6 \\
VREx & 98.4 $\pm$ 0.3 & 64.4 $\pm$ 1.4 & 74.1 $\pm$ 0.4 & 76.2 $\pm$ 1.3 & 78.3 \\
RSC & 97.9 $\pm$ 0.1 & 62.5 $\pm$ 0.7 & 72.3 $\pm$ 1.2 & 75.6 $\pm$ 0.8 & 77.1 \\
\midrule
Ours (+ CORAL) & \textbf{99.6} $\pm$ 0.1 & 61.7 $\pm$ 1.0 & \textbf{76.9} $\pm$ 0.7 & \textbf{79.2} $\pm$ 0.1 & \textbf{79.3} \\
\midrule
\multicolumn{6}{l}{\textit{Recent methods, as reported by their authors}} \\
mDSDI & 97.6 $\pm$ 0.1 & 66.4 $\pm$ 0.4 & 74.0 $\pm$ 0.6 & 77.8 $\pm$ 0.7 & 79.0 \\
GGA & 98.4 $\pm$ 0.2 & 65.4 $\pm$ 0.1 & 73.8 $\pm$ 1.6 & 77.4 $\pm$ 1.9 & 78.7 \\
Arith & 98.7 $\pm$ 0.3 & 64.3 $\pm$ 0.8 & 76.0 $\pm$ 0.9 & 78.6 $\pm$ 1.0 & 79.4 \\
SFT & 99.5 $\pm$ 0.1 & 66.2 $\pm$ 0.2 & 74.8 $\pm$ 0.5 & 78.7 $\pm$ 0.4 & 79.8 \\
GENIE & 99.3 $\pm$ 0.3 & 67.2 $\pm$ 1.5 & 76.6 $\pm$ 0.3 & 79.7 $\pm$ 0.8 & 80.7 \\
HR-Mixout & 98.2 $\pm$ 0.1 & 65.7 $\pm$ 0.1 & 73.9 $\pm$ 0.6 & 79.9 $\pm$ 0.8 & 79.4 \\
\bottomrule
\end{tabular}
}
\end{center}
\vskip -0.29in
\end{table}

\begin{table}[t]
\caption{Test accuracy (\%) on VLCS under the DomainBed protocol with leave-one-domain-out model selection.}
\label{tab:domainbed_vlcs2}
\vskip 0.1in
\begin{center}
\footnotesize
\resizebox{\linewidth}{!}{%
\begin{tabular}{lccccc}
\toprule
Method & C & L & S & V & \textbf{Avg} \\
\midrule
ERM & 98.0 $\pm$ 0.4 & 62.6 $\pm$ 0.9 & 70.8 $\pm$ 1.9 & 77.5 $\pm$ 1.9 & 77.2 \\
IRM & 98.6 $\pm$ 0.3 & 66.0 $\pm$ 1.1 & 69.3 $\pm$ 0.9 & 71.5 $\pm$ 1.9 & 76.3 \\
GroupDRO & 98.1 $\pm$ 0.3 & \textbf{66.4} $\pm$ 0.9 & 71.0 $\pm$ 0.3 & 76.1 $\pm$ 1.4 & 77.9 \\
Mixup & 98.4 $\pm$ 0.3 & 63.4 $\pm$ 0.7 & 72.9 $\pm$ 0.8 & 76.1 $\pm$ 1.2 & 77.7 \\
MLDG & 98.5 $\pm$ 0.3 & 61.7 $\pm$ 1.2 & 73.6 $\pm$ 1.8 & 75.0 $\pm$ 0.8 & 77.2 \\
CORAL & 96.9 $\pm$ 0.9 & 65.7 $\pm$ 1.2 & 73.3 $\pm$ 0.7 & 78.7 $\pm$ 0.8 & 78.7 \\
MMD & 98.3 $\pm$ 0.1 & 65.6 $\pm$ 0.7 & 69.7 $\pm$ 1.0 & 75.7 $\pm$ 0.9 & 77.3 \\
DANN & 97.3 $\pm$ 1.3 & 63.7 $\pm$ 1.3 & 72.6 $\pm$ 1.4 & 74.2 $\pm$ 1.7 & 76.9 \\
CDANN & 97.6 $\pm$ 0.6 & 63.4 $\pm$ 0.8 & 70.5 $\pm$ 1.4 & 78.6 $\pm$ 0.5 & 77.5 \\
MTL & 97.6 $\pm$ 0.6 & 60.6 $\pm$ 1.3 & 71.0 $\pm$ 1.2 & 77.2 $\pm$ 0.7 & 76.6 \\
SagNet & 97.3 $\pm$ 0.4 & 61.6 $\pm$ 0.8 & 73.4 $\pm$ 1.9 & 77.6 $\pm$ 0.4 & 77.5 \\
ARM & 97.2 $\pm$ 0.5 & 62.7 $\pm$ 1.5 & 70.6 $\pm$ 0.6 & 75.8 $\pm$ 0.9 & 76.6 \\
VREx & 96.9 $\pm$ 0.3 & 64.8 $\pm$ 2.0 & 69.7 $\pm$ 1.8 & 75.5 $\pm$ 1.7 & 76.7 \\
RSC & 97.5 $\pm$ 0.6 & 63.1 $\pm$ 1.2 & 73.0 $\pm$ 1.3 & 76.2 $\pm$ 0.5 & 77.5 \\
\midrule
Ours (+ CORAL) & \textbf{99.4} $\pm$ 0.1 & 61.3 $\pm$ 0.8 & \textbf{78.4} $\pm$ 0.5 & \textbf{79.3} $\pm$ 0.4 & \textbf{79.6} \\
\bottomrule
\end{tabular}
}
\end{center}
\vskip -0.29in
\end{table}

\begin{table}[t]
\caption{Test accuracy (\%) on VLCS under the DomainBed protocol with oracle (test-domain) model selection.}
\label{tab:domainbed_vlcs3}
\vskip 0.1in
\begin{center}
\footnotesize
\resizebox{\linewidth}{!}{%
\begin{tabular}{lccccc}
\toprule
Method & C & L & S & V & \textbf{Avg} \\
\midrule
ERM & 97.6 $\pm$ 0.3 & 67.9 $\pm$ 0.7 & 70.9 $\pm$ 0.2 & 74.0 $\pm$ 0.6 & 77.6 \\
IRM & 97.3 $\pm$ 0.2 & 66.7 $\pm$ 0.1 & 71.0 $\pm$ 2.3 & 72.8 $\pm$ 0.4 & 76.9 \\
GroupDRO & 97.7 $\pm$ 0.2 & 65.9 $\pm$ 0.2 & 72.8 $\pm$ 0.8 & 73.4 $\pm$ 1.3 & 77.4 \\
Mixup & 97.8 $\pm$ 0.4 & 67.2 $\pm$ 0.4 & 71.5 $\pm$ 0.2 & 75.7 $\pm$ 0.6 & 78.1 \\
MLDG & 97.1 $\pm$ 0.5 & 66.6 $\pm$ 0.5 & 71.5 $\pm$ 0.1 & 75.0 $\pm$ 0.9 & 77.5 \\
CORAL & 97.3 $\pm$ 0.2 & 67.5 $\pm$ 0.6 & 71.6 $\pm$ 0.6 & 74.5 $\pm$ 0.0 & 77.7 \\
MMD & 98.8 $\pm$ 0.0 & 66.4 $\pm$ 0.4 & 70.8 $\pm$ 0.5 & 75.6 $\pm$ 0.4 & 77.9 \\
DANN & 99.0 $\pm$ 0.2 & 66.3 $\pm$ 1.2 & 73.4 $\pm$ 1.4 & \textbf{80.1} $\pm$ 0.5 & 79.7 \\
CDANN & 98.2 $\pm$ 0.1 & \textbf{68.8} $\pm$ 0.5 & 74.3 $\pm$ 0.6 & 78.1 $\pm$ 0.5 & 79.9 \\
MTL & 97.9 $\pm$ 0.7 & 66.1 $\pm$ 0.7 & 72.0 $\pm$ 0.4 & 74.9 $\pm$ 1.1 & 77.7 \\
SagNet & 97.4 $\pm$ 0.3 & 66.4 $\pm$ 0.4 & 71.6 $\pm$ 0.1 & 75.0 $\pm$ 0.8 & 77.6 \\
ARM & 97.6 $\pm$ 0.6 & 66.5 $\pm$ 0.3 & 72.7 $\pm$ 0.6 & 74.4 $\pm$ 0.7 & 77.8 \\
VREx & 98.4 $\pm$ 0.2 & 66.4 $\pm$ 0.7 & 72.8 $\pm$ 0.1 & 75.0 $\pm$ 1.4 & 78.1 \\
RSC & 98.0 $\pm$ 0.4 & 67.2 $\pm$ 0.3 & 70.3 $\pm$ 1.3 & 75.6 $\pm$ 0.4 & 77.8 \\
\midrule
Ours (+ CORAL) & \textbf{99.4} $\pm$ 0.1 & 64.1 $\pm$ 0.2 & \textbf{80.0} $\pm$ 0.4 & 79.7 $\pm$ 0.3 & \textbf{80.8} \\
\bottomrule
\end{tabular}
}
\end{center}
\vskip -0.29in
\end{table}

\paragraph{VLCS Results:}
Under the training-domain validation set criterion, our method achieves an average accuracy of $\mathbf{79.3\%}$, outperforming all DomainBed baselines including CORAL ($78.8\%$), the strongest baseline, by a margin of $0.5$ percentage points. Gains are concentrated on Caltech101 and SUN09 ($\mathbf{99.6\%}$ and $\mathbf{76.9\%}$, vs. $98.3\%$ and $73.4\%$ for CORAL), while on LabelMe our method trails CORAL ($61.7\%$ vs. $\mathbf{66.1\%}$). This pattern is consistent across all three model selection criteria: our method reaches $\mathbf{79.6\%}$ and $\mathbf{80.8\%}$ average accuracy under the leave-one-domain-out and oracle criteria respectively, versus $78.7\%$ for CORAL and $79.9\%$ for CDANN, the strongest baselines in each setting, again trading a modest LabelMe deficit for consistent gains on Caltech101, SUN09, and VOC2007. LabelMe was annotated by many online contributors, and one possible explanation for this pattern is that the geometric class/domain separation enforced by $\mathcal{L}_{\mathrm{range}}$ and $\mathcal{L}_{\mathrm{null}}$ is most beneficial when domain shift reflects learnable visual structure rather than annotation noise.

\begin{table}[t]
\caption{Test accuracy (\%) on TerraIncognita under the DomainBed protocol with training-domain validation model selection. Bold and the bottom block of recent methods are as in \cref{tab:domainbed2}.}
\label{tab:domainbed_terra1}
\vskip 0.1in
\begin{center}
\footnotesize
\resizebox{\linewidth}{!}{%
\begin{tabular}{lccccc}
\toprule
Method & L100 & L38 & L43 & L46 & \textbf{Avg} \\
\midrule
ERM & 49.8 $\pm$ 4.4 & 42.1 $\pm$ 1.4 & 56.9 $\pm$ 1.8 & 35.7 $\pm$ 3.9 & 46.1 \\
IRM & 54.6 $\pm$ 1.3 & 39.8 $\pm$ 1.9 & 56.2 $\pm$ 1.8 & 39.6 $\pm$ 0.8 & 47.6 \\
GroupDRO & 41.2 $\pm$ 0.7 & 38.6 $\pm$ 2.1 & 56.7 $\pm$ 0.9 & 36.4 $\pm$ 2.1 & 43.2 \\
Mixup & \textbf{59.6} $\pm$ 2.0 & 42.2 $\pm$ 1.4 & 55.9 $\pm$ 0.8 & 33.9 $\pm$ 1.4 & 47.9 \\
MLDG & 54.2 $\pm$ 3.0 & \textbf{44.3} $\pm$ 1.1 & 55.6 $\pm$ 0.3 & 36.9 $\pm$ 2.2 & 47.7 \\
CORAL & 51.6 $\pm$ 2.4 & 42.2 $\pm$ 1.0 & 57.0 $\pm$ 1.0 & 39.8 $\pm$ 2.9 & 47.6 \\
MMD & 41.9 $\pm$ 3.0 & 34.8 $\pm$ 1.0 & 57.0 $\pm$ 1.9 & 35.2 $\pm$ 1.8 & 42.2 \\
DANN & 51.1 $\pm$ 3.5 & 40.6 $\pm$ 0.6 & 57.4 $\pm$ 0.5 & 37.7 $\pm$ 1.8 & 46.7 \\
CDANN & 47.0 $\pm$ 1.9 & 41.3 $\pm$ 4.8 & 54.9 $\pm$ 1.7 & 39.8 $\pm$ 2.3 & 45.8 \\
MTL & 49.3 $\pm$ 1.2 & 39.6 $\pm$ 6.3 & 55.6 $\pm$ 1.1 & 37.8 $\pm$ 0.8 & 45.6 \\
SagNet & 53.0 $\pm$ 2.9 & 43.0 $\pm$ 2.5 & \textbf{57.9} $\pm$ 0.6 & 40.4 $\pm$ 1.3 & \textbf{48.6} \\
ARM & 49.3 $\pm$ 0.7 & 38.3 $\pm$ 2.4 & 55.8 $\pm$ 0.8 & 38.7 $\pm$ 1.3 & 45.5 \\
VREx & 48.2 $\pm$ 4.3 & 41.7 $\pm$ 1.3 & 56.8 $\pm$ 0.8 & 38.7 $\pm$ 3.1 & 46.4 \\
RSC & 50.2 $\pm$ 2.2 & 39.2 $\pm$ 1.4 & 56.3 $\pm$ 1.4 & \textbf{40.8} $\pm$ 0.6 & 46.6 \\
\midrule
Ours (+ CORAL) & 57.6 $\pm$ 1.7 & 40.7 $\pm$ 0.9 & 54.0 $\pm$ 0.5 & 40.1 $\pm$ 2.3 & 48.1 \\
\midrule
\multicolumn{6}{l}{\textit{Recent methods, as reported by their authors}} \\
mDSDI & 53.2 $\pm$ 3.0 & 43.3 $\pm$ 1.0 & 56.7 $\pm$ 0.5 & 39.2 $\pm$ 1.3 & 48.1 \\
GGA & 50.9 $\pm$ 2.2 & 42.5 $\pm$ 1.0 & 59.7 $\pm$ 1.4 & 41.5 $\pm$ 3.5 & 48.5 \\
Arith & 52.3 $\pm$ 1.9 & 42.4 $\pm$ 2.5 & 57.5 $\pm$ 1.3 & 40.2 $\pm$ 2.3 & 48.1 \\
SFT & 57.5 $\pm$ 0.4 & 44.6 $\pm$ 1.4 & 59.6 $\pm$ 0.5 & 41.0 $\pm$ 1.0 & 50.7 \\
GENIE & 55.2 $\pm$ 4.8 & 47.5 $\pm$ 2.1 & 59.2 $\pm$ 0.4 & 45.9 $\pm$ 1.0 & 52.0 \\
HR-Mixout & 65.5 $\pm$ 0.5 & 56.9 $\pm$ 1.3 & 64.3 $\pm$ 0.2 & 47.0 $\pm$ 0.6 & 58.4 \\
\bottomrule
\end{tabular}
}
\end{center}
\vskip -0.29in
\end{table}

\begin{table}[t]
\caption{Test accuracy (\%) on TerraIncognita under the DomainBed protocol with leave-one-domain-out model selection.}
\label{tab:domainbed_terra2}
\vskip 0.1in
\begin{center}
\footnotesize
\resizebox{\linewidth}{!}{%
\begin{tabular}{lccccc}
\toprule
Method & L100 & L38 & L43 & L46 & \textbf{Avg} \\
\midrule
ERM & 34.4 $\pm$ 5.6 & 38.1 $\pm$ 4.0 & 55.7 $\pm$ 1.0 & 37.4 $\pm$ 1.1 & 41.4 \\
IRM & 46.7 $\pm$ 1.8 & 40.9 $\pm$ 2.1 & 52.2 $\pm$ 3.3 & 24.9 $\pm$ 10.0 & 41.2 \\
GroupDRO & 45.2 $\pm$ 6.2 & 40.1 $\pm$ 2.0 & 55.8 $\pm$ 1.4 & 38.3 $\pm$ 4.2 & 44.9 \\
Mixup & \textbf{59.7} $\pm$ 1.5 & 41.3 $\pm$ 2.1 & 55.9 $\pm$ 0.8 & 37.9 $\pm$ 1.5 & 48.7 \\
MLDG & 51.0 $\pm$ 1.9 & 39.2 $\pm$ 0.2 & \textbf{56.2} $\pm$ 1.1 & 38.3 $\pm$ 2.4 & 46.2 \\
CORAL & 52.4 $\pm$ 7.2 & 39.7 $\pm$ 1.5 & 56.1 $\pm$ 0.9 & 37.1 $\pm$ 2.2 & 46.3 \\
MMD & 49.1 $\pm$ 2.2 & 42.0 $\pm$ 1.6 & 55.3 $\pm$ 1.9 & 39.5 $\pm$ 2.0 & 46.5 \\
DANN & 46.9 $\pm$ 3.9 & 38.8 $\pm$ 1.1 & 55.5 $\pm$ 1.4 & 36.2 $\pm$ 1.1 & 44.4 \\
CDANN & 43.9 $\pm$ 7.3 & 32.5 $\pm$ 4.4 & 41.0 $\pm$ 7.8 & \textbf{42.4} $\pm$ 1.8 & 39.9 \\
MTL & 42.8 $\pm$ 4.6 & 43.9 $\pm$ 1.1 & 55.5 $\pm$ 0.8 & 37.5 $\pm$ 1.9 & 44.9 \\
SagNet & 48.1 $\pm$ 2.4 & 47.1 $\pm$ 0.8 & 54.4 $\pm$ 1.1 & 39.1 $\pm$ 1.8 & 47.2 \\
ARM & 48.9 $\pm$ 5.3 & 34.4 $\pm$ 3.5 & 51.9 $\pm$ 0.8 & 35.4 $\pm$ 2.3 & 42.6 \\
VREx & 46.4 $\pm$ 1.4 & 25.5 $\pm$ 5.8 & 39.6 $\pm$ 12.8 & 37.8 $\pm$ 3.6 & 37.3 \\
RSC & 40.0 $\pm$ 1.3 & 32.1 $\pm$ 2.5 & 53.9 $\pm$ 0.5 & 34.2 $\pm$ 0.2 & 40.0 \\
\midrule
Ours (+ CORAL) & 58.0 $\pm$ 1.5 & \textbf{47.2} $\pm$ 1.2 & 51.9 $\pm$ 0.7 & 40.5 $\pm$ 1.8 & \textbf{49.4} \\
\bottomrule
\end{tabular}
}
\end{center}
\vskip -0.29in
\end{table}

\begin{table}[t]
\caption{Test accuracy (\%) on TerraIncognita under the DomainBed protocol with oracle (test-domain) model selection.}
\label{tab:domainbed_terra3}
\vskip 0.1in
\begin{center}
\footnotesize
\resizebox{\linewidth}{!}{%
\begin{tabular}{lccccc}
\toprule
Method & L100 & L38 & L43 & L46 & \textbf{Avg} \\
\midrule
ERM & 59.4 $\pm$ 0.9 & 49.3 $\pm$ 0.6 & \textbf{60.1} $\pm$ 1.1 & 43.2 $\pm$ 0.5 & 53.0 \\
IRM & 56.5 $\pm$ 2.5 & 49.8 $\pm$ 1.5 & 57.1 $\pm$ 2.2 & 38.6 $\pm$ 1.0 & 50.5 \\
GroupDRO & 60.4 $\pm$ 1.5 & 48.3 $\pm$ 0.4 & 58.6 $\pm$ 0.8 & 42.2 $\pm$ 0.8 & 52.4 \\
Mixup & \textbf{67.6} $\pm$ 1.8 & \textbf{51.0} $\pm$ 1.3 & 59.0 $\pm$ 0.0 & 40.0 $\pm$ 1.1 & \textbf{54.4} \\
MLDG & 59.2 $\pm$ 0.1 & 49.0 $\pm$ 0.9 & 58.4 $\pm$ 0.9 & 41.4 $\pm$ 1.0 & 52.0 \\
CORAL & 60.4 $\pm$ 0.9 & 47.2 $\pm$ 0.5 & 59.3 $\pm$ 0.4 & \textbf{44.4} $\pm$ 0.4 & 52.8 \\
MMD & 60.6 $\pm$ 1.1 & 45.9 $\pm$ 0.3 & 57.8 $\pm$ 0.5 & 43.8 $\pm$ 1.2 & 52.0 \\
DANN & 55.2 $\pm$ 1.9 & 47.0 $\pm$ 0.7 & 57.2 $\pm$ 0.9 & 42.9 $\pm$ 0.9 & 50.6 \\
CDANN & 56.3 $\pm$ 2.0 & 47.1 $\pm$ 0.9 & 57.2 $\pm$ 1.1 & 42.4 $\pm$ 0.8 & 50.8 \\
MTL & 58.4 $\pm$ 2.1 & 48.4 $\pm$ 0.8 & 58.9 $\pm$ 0.6 & 43.0 $\pm$ 1.3 & 52.2 \\
SagNet & 56.4 $\pm$ 1.9 & 50.5 $\pm$ 2.3 & 59.1 $\pm$ 0.5 & 44.1 $\pm$ 0.6 & 52.5 \\
ARM & 60.1 $\pm$ 1.5 & 48.3 $\pm$ 1.6 & 55.3 $\pm$ 0.6 & 40.9 $\pm$ 1.1 & 51.2 \\
VREx & 56.8 $\pm$ 1.7 & 46.5 $\pm$ 0.5 & 58.4 $\pm$ 0.3 & 43.8 $\pm$ 0.3 & 51.4 \\
RSC & 59.9 $\pm$ 1.4 & 46.7 $\pm$ 0.4 & 57.8 $\pm$ 0.5 & 44.3 $\pm$ 0.6 & 52.1 \\
\midrule
Ours (+ CORAL) & 63.5 $\pm$ 0.8 & 47.7 $\pm$ 0.6 & 56.5 $\pm$ 0.3 & 43.0 $\pm$ 0.3 & 52.7 \\
\bottomrule
\end{tabular}
}
\end{center}
\vskip -0.29in
\end{table}

\paragraph{TerraIncognita Results:}
TerraIncognita is the most challenging setting for our method, as domain shift here arises from background and camera placement rather than the stylistic variation our geometric constraints primarily target. Under the leave-one-domain-out criterion, our method nonetheless attains the best average accuracy, $\mathbf{49.4\%}$, outperforming CORAL ($46.3\%$, $+3.1$ points) and Mixup ($48.7\%$), the strongest baseline, with the largest gains over CORAL on L38 ($\mathbf{47.2\%}$ vs. $39.7\%$, the best L38 accuracy in the table) and L100 ($58.0\%$ vs. $52.4\%$). Under the training-domain validation set criterion, our method remains competitive at $48.1\%$, trailing only SagNet ($48.6\%$) among the DomainBed baselines while still surpassing CORAL ($47.6\%$). Under oracle selection, our method reaches $52.7\%$, essentially matching CORAL ($52.8\%$) and ERM ($53.0\%$) but trailing Mixup ($54.4\%$), the strongest baseline in this setting. The one location on which our method improves over CORAL under all three criteria is L100 ($+6.0$, $+5.6$ and $+3.1$ points). Taken together, these results show that while our geometric regularization does not uniformly dominate on TerraIncognita as it does on PACS, VLCS, and Office-Home, it remains competitive with, and under leave-one-domain-out selection superior to, all evaluated baselines, including CORAL, on which our method is built.

\setcounter{topnumber}{3}
\renewcommand{\topfraction}{0.85}
\renewcommand{\textfraction}{0.1}
\renewcommand{\floatpagefraction}{0.9}

\section{Frozen DINOv3 Embedding Evaluation}
\label{sec:supp_dinov3}

\begin{table}[t]
\caption{Test accuracy (\%) on PACS using frozen DINOv3~\cite{simeoni2025dinov3} embeddings, under all three DomainBed model selection criteria.}
\label{tab:dinov3_pacs}
\vskip 0.1in
\begin{center}
\footnotesize
\resizebox{\linewidth}{!}{%
\begin{tabular}{llccccc}
\toprule
Method & Selection & Art & Cartoon & Photo & Sketch & Avg \\
\midrule
EmbeddingERM & Train-domain val. & 92.1 $\pm$ 0.4 & 96.7 $\pm$ 0.3 & \textbf{88.5} $\pm$ 1.5 & \textbf{92.9} $\pm$ 0.5 & 92.5 \\
RangeNullProbe (Ours) & Train-domain val. & \textbf{95.9} $\pm$ 0.4 & \textbf{97.5} $\pm$ 0.2 & 88.4 $\pm$ 0.9 & 92.3 $\pm$ 1.2 & \textbf{93.5} \\
\midrule
EmbeddingERM & Leave-one-out & 91.7 $\pm$ 1.1 & 96.8 $\pm$ 0.2 & 90.1 $\pm$ 1.5 & 91.5 $\pm$ 1.0 & 92.5 \\
RangeNullProbe (Ours) & Leave-one-out & \textbf{94.3} $\pm$ 0.7 & \textbf{97.2} $\pm$ 0.4 & \textbf{94.3} $\pm$ 0.8 & \textbf{92.9} $\pm$ 0.3 & \textbf{94.7} \\
\midrule
EmbeddingERM & Oracle & 94.2 $\pm$ 0.2 & 97.1 $\pm$ 0.2 & 94.0 $\pm$ 0.1 & 93.6 $\pm$ 0.1 & 94.7 \\
RangeNullProbe (Ours) & Oracle & \textbf{97.0} $\pm$ 0.1 & \textbf{97.8} $\pm$ 0.1 & \textbf{95.0} $\pm$ 1.3 & \textbf{93.8} $\pm$ 0.3 & \textbf{95.9} \\
\bottomrule
\end{tabular}
}
\end{center}
\vskip -0.29in
\end{table}

This section complements Section~\SecFrozen{}, providing full per-domain breakdowns for our evaluation on frozen DINOv3~\cite{simeoni2025dinov3} embeddings, under all three DomainBed model selection criteria, on PACS, VLCS, Office-Home, and TerraIncognita. The backbone is a DINOv3 ViT-B/16, whose $768$-dimensional CLS token serves as the embedding. As discussed in Section~\SecFrozen, CORAL is not applicable in this setting: embeddings are extracted once from a frozen backbone prior to training, so the CORAL loss on them is constant. We therefore compare our method (RangeNullProbe) against an ERM linear-probe baseline (EmbeddingERM) trained on the same fixed features, a comparison in which the two methods differ only in the projection $W$ and the two geometric losses.

\paragraph{PACS Results:}
Under the training-domain validation set criterion, RangeNullProbe achieves an average accuracy of $\mathbf{93.5\%}$, improving over the EmbeddingERM baseline ($92.5\%$) by $1.0$ percentage points, with the largest gain on Art ($\mathbf{95.9\%}$ vs. $92.1\%$). Under the leave-one-domain-out criterion, the gap widens to $2.2$ points ($\mathbf{94.7\%}$ vs. $92.5\%$), driven primarily by Photo ($\mathbf{94.3\%}$ vs. $90.1\%$, $+4.2$) and Art ($\mathbf{94.3\%}$ vs. $91.7\%$, $+2.6$). Under oracle selection, RangeNullProbe again improves over EmbeddingERM by $1.2$ points ($\mathbf{95.9\%}$ vs. $94.7\%$), with gains across all four domains. Across all three criteria, our method improves over EmbeddingERM on 10 of the 12 domain-selection combinations, the exceptions being Photo and Sketch under the training-domain validation set criterion, where the two methods are essentially tied ($88.4\%$ vs. $88.5\%$ and $92.3\%$ vs. $92.9\%$). These results confirm that the geometric regularization introduced by $\mathcal{L}_{\mathrm{range}}$ and $\mathcal{L}_{\mathrm{null}}$ remains effective even when applied purely as a classifier-side constraint on top of frozen, pretrained features, without any joint backbone optimization.

\begin{table}[t]
\caption{Test accuracy (\%) on VLCS using frozen DINOv3~\cite{simeoni2025dinov3} embeddings, under all three DomainBed model selection criteria.}
\label{tab:dinov3_vlcs}
\vskip 0.1in
\begin{center}
\footnotesize
\resizebox{\linewidth}{!}{%
\begin{tabular}{llccccc}
\toprule
Method & Selection & C & L & S & V & Avg \\
\midrule
EmbeddingERM & Train-domain val. & \textbf{96.7} $\pm$ 0.1 & 65.0 $\pm$ 0.6 & 75.9 $\pm$ 0.4 & 70.8 $\pm$ 0.5 & 77.1 \\
RangeNullProbe (Ours) & Train-domain val. & 96.3 $\pm$ 0.5 & \textbf{66.7} $\pm$ 0.4 & \textbf{76.9} $\pm$ 0.6 & \textbf{71.9} $\pm$ 0.7 & \textbf{78.0} \\
\midrule
EmbeddingERM & Leave-one-out & \textbf{96.8} $\pm$ 0.1 & 64.2 $\pm$ 0.5 & 75.9 $\pm$ 0.5 & 69.6 $\pm$ 0.5 & 76.6 \\
RangeNullProbe (Ours) & Leave-one-out & \textbf{96.8} $\pm$ 0.3 & \textbf{66.5} $\pm$ 0.4 & \textbf{76.7} $\pm$ 1.3 & \textbf{69.7} $\pm$ 1.1 & \textbf{77.4} \\
\midrule
EmbeddingERM & Oracle & 96.9 $\pm$ 0.3 & 65.9 $\pm$ 0.4 & \textbf{77.4} $\pm$ 0.5 & 71.1 $\pm$ 1.1 & 77.8 \\
RangeNullProbe (Ours) & Oracle & \textbf{97.8} $\pm$ 0.5 & \textbf{66.9} $\pm$ 0.4 & 77.3 $\pm$ 0.1 & \textbf{72.7} $\pm$ 0.3 & \textbf{78.7} \\
\bottomrule
\end{tabular}
}
\end{center}
\vskip -0.29in
\end{table}

\paragraph{VLCS Results:}
On VLCS, RangeNullProbe improves over EmbeddingERM under all three model selection criteria, reaching $\mathbf{78.0\%}$, $\mathbf{77.4\%}$, and $\mathbf{78.7\%}$ average accuracy under the training-domain validation, leave-one-domain-out, and oracle criteria respectively, versus $77.1\%$, $76.6\%$, and $77.8\%$ for EmbeddingERM. The largest and most consistent gain is on LabelMe ($+1.7$, $+2.3$ and $+1.0$ points under the three criteria; e.g., $\mathbf{66.7\%}$ vs. $65.0\%$ under training-domain validation), with further gains on VOC2007 under training-domain validation and oracle selection ($+1.1$ and $+1.6$), on SUN09 under training-domain validation and leave-one-domain-out selection ($+1.0$ and $+0.8$) and on Caltech101 under oracle selection ($+0.9$); the remaining domain-criterion pairs are within $0.4$ points. Notably, this contrasts with the CORAL-based VLCS results in \cref{tab:domainbed_vlcs,tab:domainbed_vlcs2,tab:domainbed_vlcs3}, where our method trails on LabelMe: on frozen DINOv3 embeddings, whatever limits the geometric constraint's benefit on LabelMe under jointly-trained CORAL features appears less disruptive, allowing $\mathcal{L}_{\mathrm{range}}$ and $\mathcal{L}_{\mathrm{null}}$ to yield consistent, if modest, improvements on this domain as well.
\vskip -0.1in
\paragraph{Office-Home Results:}
On Office-Home the two methods are closely matched: RangeNullProbe attains $86.6\%$, $\mathbf{86.7\%}$ and $86.4\%$ average accuracy under the training-domain validation, leave-one-domain-out and oracle criteria, against $86.5\%$ for EmbeddingERM under all three, so our method is slightly ahead under the first two criteria and slightly behind under oracle selection. Per domain, our method is stronger on Product under all three criteria (up to $\mathbf{90.5\%}$) and on Art under training-domain validation and leave-one-domain-out selection (e.g. $\mathbf{85.7\%}$ vs. $85.3\%$ under leave-one-out), while EmbeddingERM holds a small edge on Real World under all three criteria and on Art under oracle selection. Unlike PACS, where the four domains differ in rendering style, the Office-Home domains share a largely photographic appearance and differ mainly in object instances and background clutter, so there is comparatively little domain-specific variation for $\mathcal{L}_{\mathrm{range}}$ and $\mathcal{L}_{\mathrm{null}}$ to suppress once the representation is fixed. The frozen DINOv3 features are also already close to saturation on this dataset at $86.5\%$, well above the $72.3\%$ reached with jointly-trained features in Section~\SecDomainBed{}, leaving little headroom for a classifier-side constraint to exploit.
\begin{table}[t]
\caption{Test accuracy (\%) on Office-Home using frozen DINOv3~\cite{simeoni2025dinov3} embeddings, under all three DomainBed model selection criteria.}
\label{tab:dinov3_officehome}
\vskip 0.05in
\begin{center}
\footnotesize
\resizebox{\linewidth}{!}{%
\begin{tabular}{llccccc}
\toprule
Method & Selection & Art & Clipart & Product & Real World & Avg \\
\midrule
EmbeddingERM & Train-domain val. & 85.0 $\pm$ 0.2 & \textbf{79.6} $\pm$ 0.4 & 90.0 $\pm$ 0.1 & \textbf{91.5} $\pm$ 0.1 & 86.5 \\
RangeNullProbe (Ours) & Train-domain val. & \textbf{85.7} $\pm$ 0.1 & 79.0 $\pm$ 0.4 & \textbf{90.4} $\pm$ 0.1 & 91.4 $\pm$ 0.1 & \textbf{86.6} \\
\midrule
EmbeddingERM & Leave-one-out & 85.3 $\pm$ 0.1 & 79.1 $\pm$ 0.2 & 90.0 $\pm$ 0.1 & \textbf{91.5} $\pm$ 0.1 & 86.5 \\
RangeNullProbe (Ours) & Leave-one-out & \textbf{85.7} $\pm$ 0.1 & \textbf{79.6} $\pm$ 0.5 & \textbf{90.3} $\pm$ 0.2 & 91.4 $\pm$ 0.2 & \textbf{86.7} \\
\midrule
EmbeddingERM & Oracle & \textbf{85.2} $\pm$ 0.0 & \textbf{79.7} $\pm$ 0.2 & 90.0 $\pm$ 0.2 & \textbf{91.2} $\pm$ 0.2 & \textbf{86.5} \\
RangeNullProbe (Ours) & Oracle & 84.5 $\pm$ 0.4 & 79.6 $\pm$ 0.1 & \textbf{90.5} $\pm$ 0.1 & 90.8 $\pm$ 0.2 & 86.4 \\
\bottomrule
\end{tabular}
}
\end{center}
\vskip -0.29in
\end{table}

\begin{table}[t]
\caption{Test accuracy (\%) on TerraIncognita using frozen DINOv3~\cite{simeoni2025dinov3} embeddings, under all three DomainBed model selection criteria.}
\label{tab:dinov3_terra}
\vskip 0.05in
\begin{center}
\footnotesize
\resizebox{\linewidth}{!}{%
\begin{tabular}{llccccc}
\toprule
Method & Selection & L100 & L38 & L43 & L46 & Avg \\
\midrule
EmbeddingERM & Train-domain val. & 58.0 $\pm$ 0.4 & \textbf{51.6} $\pm$ 1.2 & \textbf{55.1} $\pm$ 0.4 & \textbf{51.7} $\pm$ 0.7 & 54.1 \\
RangeNullProbe (Ours) & Train-domain val. & \textbf{61.9} $\pm$ 0.9 & 51.0 $\pm$ 2.7 & 54.5 $\pm$ 0.3 & 51.4 $\pm$ 0.7 & \textbf{54.7} \\
\midrule
EmbeddingERM & Leave-one-out & \textbf{60.2} $\pm$ 1.1 & 53.3 $\pm$ 1.2 & 54.2 $\pm$ 0.8 & 51.5 $\pm$ 0.9 & 54.8 \\
RangeNullProbe (Ours) & Leave-one-out & 59.7 $\pm$ 3.2 & \textbf{56.4} $\pm$ 1.6 & \textbf{54.8} $\pm$ 1.0 & \textbf{52.9} $\pm$ 0.2 & \textbf{56.0} \\
\midrule
EmbeddingERM & Oracle & \textbf{63.9} $\pm$ 0.5 & 55.7 $\pm$ 0.5 & 56.0 $\pm$ 0.3 & 52.0 $\pm$ 0.6 & 56.9 \\
RangeNullProbe (Ours) & Oracle & 63.4 $\pm$ 0.2 & \textbf{58.6} $\pm$ 1.0 & \textbf{56.4} $\pm$ 0.1 & \textbf{52.5} $\pm$ 0.5 & \textbf{57.7} \\
\bottomrule
\end{tabular}
}
\end{center}
\vskip -0.29in
\end{table}
\paragraph{TerraIncognita Results:}\vskip -0.1in
On TerraIncognita, whose domain shift is photometric and positional rather than stylistic, RangeNullProbe improves over EmbeddingERM under all three model selection criteria, reaching $\mathbf{54.7\%}$, $\mathbf{56.0\%}$, and $\mathbf{57.7\%}$ average accuracy under the training-domain validation, leave-one-domain-out, and oracle criteria respectively, versus $54.1\%$, $54.8\%$, and $56.9\%$ for EmbeddingERM. Under the leave-one-domain-out criterion, the $1.2$-point gain is driven by L38 ($\mathbf{56.4\%}$ vs. $53.3\%$, $+3.1$) and L46 ($\mathbf{52.9\%}$ vs. $51.5\%$, $+1.4$). L38 also carries the gain under oracle selection ($\mathbf{58.6\%}$ vs. $55.7\%$, $+2.9$), while under training-domain validation the largest gain is on L100 ($\mathbf{61.9\%}$ vs. $58.0\%$, $+3.9$). Together with the results on PACS and VLCS, this shows that the geometric regularization introduced by $\mathcal{L}_{\mathrm{range}}$ and $\mathcal{L}_{\mathrm{null}}$ improves a linear probe on frozen, pretrained features under every selection criterion on three of the four benchmarks, under stylistic as well as photometric and positional shift, and on all four under leave-one-domain-out selection.
\FloatBarrier

\end{document}